%% file: main.tex
\pdfoutput=1
\documentclass[10pt,twocolumn,letterpaper]{article}
\usepackage[pagenumbers]{cvpr}
\usepackage{amsmath,amssymb,booktabs,graphicx,tikz}
\usetikzlibrary{arrows.meta,positioning}
\definecolor{cvprblue}{rgb}{0.21,0.49,0.74}
\usepackage[pagebackref,breaklinks,colorlinks,allcolors=cvprblue]{hyperref}
\usepackage{multirow}
\usepackage{xcolor}
\usepackage{colortbl}
\usepackage{tabularx}
\usepackage{placeins}
\def\confName{CVPR}
\def\confYear{2027}
\title{FlowState: Task-Specific Geometric State for Frugal Optical Flow}
\author{%
  Naitri Rajyaguru, Joshua Au, Yiqian Li, Cornelia Ferm{\"u}ller, Yiannis Aloimonos\\[-2pt]
  {\normalsize University of Maryland, College Park}
}

\makeatletter
\g@addto@macro\@maketitle{%
  \noindent\begin{minipage}{\textwidth}
    \centering
    \includegraphics[width=\linewidth]{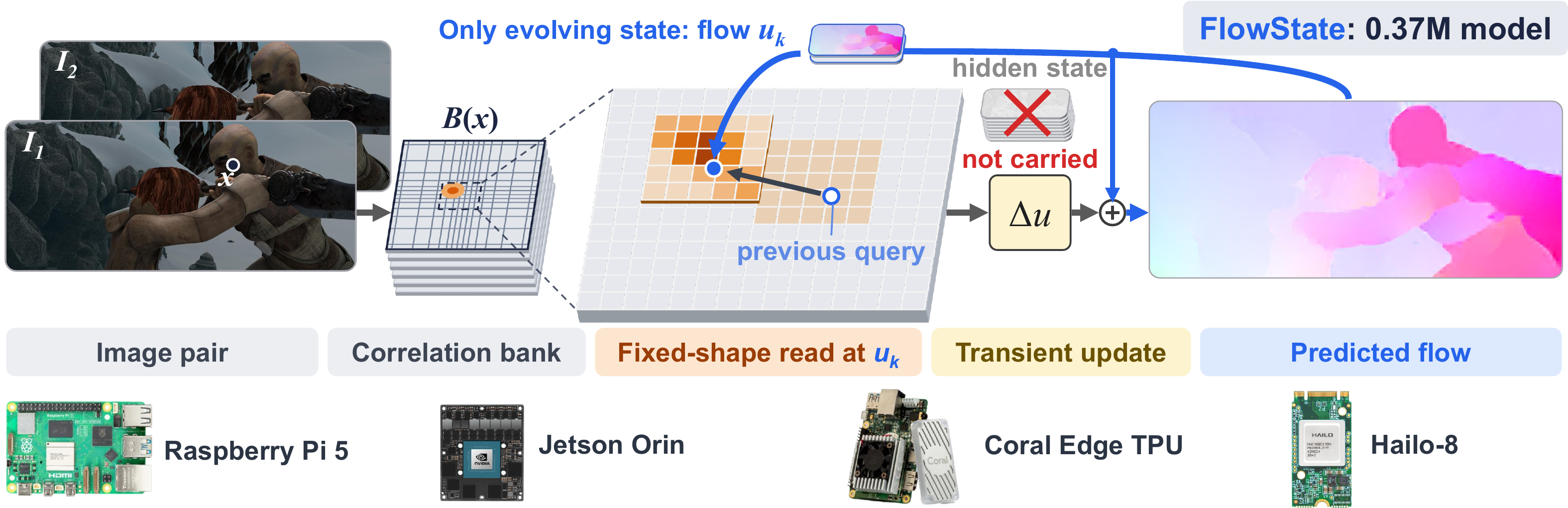}
    \captionsetup{hypcap=false}
    \captionof{figure}{\textbf{FlowState overview.} The current flow is the only state carried between updates and guides fixed-shape correspondence retrieval. This compact refinement design transfers to five existing decoders and our model is evaluated on Raspberry Pi 5, Jetson Orin, Coral Edge TPU, and Hailo-8.}
    \label{fig:flowstate_pipeline}
  \end{minipage}\par\vspace{-2pt}
}
\makeatother
\definecolor{FlowStateTint}{RGB}{234,242,250}
\definecolor{FlowStateBlue}{RGB}{35,78,127}
\begin{document}
\raggedbottom
\hyphenpenalty=10000\emergencystretch=1.5em 
\maketitle


\begin{abstract}
Accurate optical flow estimation remains challenging on resource-constrained devices, where memory and computation are limited. We introduce FlowState, a compact optical flow model in which the estimated motion itself serves as the memory that guides subsequent refinement. Rather than carrying large feature maps between updates, FlowState retains only the current displacement and uses it to dynamically retrieve correspondence information around the predicted motion. This enables accurate iterative refinement with far fewer computational resources. Across six decoder families, removing learned recurrent history reduces carried-state storage by 33--65$\times$, with little accuracy change in most cases. We further show that this compact refinement design transfers to five existing architectures, reducing parameters and computation by up to 67.8\% and 70.2\%, respectively. FlowState achieves competitive Sintel accuracy with only 0.369M parameters and reduces peak GPU memory by more than 7$\times$ at $1088\times1920$ relative to the compared baselines. We also evaluate it on embedded processors and neural accelerators. Together, these results show that task-specific geometric state can support compact, transferable optical flow.
\end{abstract}
\input{sec/introv3}
\input{sec/relatedwork_v2}
\input{sec/methodv2}

\input{sec/experiments}

\input{sec/discussion_conclusion}


\FloatBarrier
{\small
\bibliographystyle{ieeenat_fullname}
\bibliography{main}
}
\clearpage
\appendix
\maketitlesupplementary
\captionsetup{font=small,skip=5pt}
\setcounter{topnumber}{4}\setcounter{dbltopnumber}{4}\setcounter{totalnumber}{6}
\renewcommand{\topfraction}{0.9}\renewcommand{\dbltopfraction}{0.9}
\renewcommand{\textfraction}{0.07}\renewcommand{\floatpagefraction}{0.6}\renewcommand{\dblfloatpagefraction}{0.6}
\setlength{\parskip}{0pt}
\setlength{\textfloatsep}{10pt plus 2pt minus 2pt}
\setlength{\intextsep}{6pt}
\renewcommand{\arraystretch}{1.12}
\makeatletter
\renewcommand\paragraph{\@startsection{paragraph}{4}{\z@}{0.9ex plus 0.2ex minus 0.1ex}{-0.8em}{\normalfont\normalsize\bfseries}}
\makeatother
\renewcommand{\theHsection}{S\arabic{section}}
\renewcommand{\theHtable}{S\arabic{table}}
\renewcommand{\theHfigure}{S\arabic{figure}}
\renewcommand{\theHequation}{S\arabic{equation}}
\graphicspath{{./}{supp/}}
\input{supp/body}

\FloatBarrier
\end{document}

%% file: sec/introv3.tex
\section{Introduction}

Optical flow estimates the apparent motion of pixels between consecutive video frames. It supports applications such as navigation, object tracking, and dynamic scene understanding \cite{fs_new_nanoflow,fs_mft,fs_ofmslam}. Many of these applications require processing video directly on devices with limited memory and computation \cite{sanket2018gapflyt,fs_new_nanoflow}. Estimating flow involves finding corresponding locations between frames. Modern networks compare visual features to identify possible matches, often storing their similarity scores in a cost volume. Since a single prediction may be inaccurate, many methods improve an initial motion estimate over several steps. In flow-guided methods, each step retrieves matching evidence near the predicted motion and uses it to refine the estimate \cite{fs_new_raft,fs_new_irr,wang2024searaft,morimitsu2024rapidflow}.

This repeated refinement introduces several costs. Cost volumes and intermediate features occupy memory, each update adds computation, and retrieving matches at locations determined by the current flow requires operations that some neural accelerators cannot execute directly \cite{fs_new_dift,fs_new_tinyflow}. Previous work has addressed these costs through smaller networks, efficient refinement, and cheaper correspondence computation \cite{fs_fastflow,morimitsu2024rpknet,morimitsu2024rapidflow,fs_new_briedis,fs_new_recover}. However, reducing model size alone does not eliminate the memory required for correspondence or the operations needed to retrieve it. Making iterative optical flow frugal therefore requires considering both what information is retained between updates and how that information is used.

Many iterative decoders carry a learned hidden state between updates in addition to the current flow. The hidden state retains information from previous updates, while the flow already describes the estimated motion and indicates where to look for better matches. Although flow-guided matching is well established \cite{fs_new_pwc,fs_new_devon,fs_new_raft}, it remains unclear whether a separate learned state is necessary for iterative refinement. Moreover, removing this state alone would leave the computation and correspondence lookup required at each update unchanged. This motivates us to examine whether flow can serve as the only evolving decoder state, and how the remaining refinement can be made more efficient without losing motion-directed matching.

We introduce FlowState, a frugal optical-flow model that uses the current displacement as its only evolving decoder state. It combines compact motion updates with a nonuniform correlation bank that preserves motion-directed matching through fixed-shape operations. Together, these components reduce the costs of carrying state, refining motion, and storing correspondence while retaining flow-guided refinement.

Across six decoder families, removing learned recurrent history reduces carried-state storage by $33$--$65\times$, with little accuracy change in most cases. Removing motion-directed matching substantially worsens accuracy, confirming its importance to refinement. We also adapt the design to five existing decoders. FlowState achieves competitive Sintel accuracy with only $0.369$M parameters and uses $7.6\times$ less peak GPU memory than RAPIDFlow at $1088\times1920$. We evaluate embedded execution on Raspberry Pi 5 and Jetson Orin, as well as on Coral Edge TPU and Hailo-8.

Our main contributions are:
\begin{enumerate}
    \item We introduce \textbf{FlowState}, a compact optical-flow model achieving strong accuracy with only $0.369$M parameters.

    \item We develop a frugal refinement design combining flow-only state, compact updates, and structured motion-directed correspondence, and investigate its transfer across decoder architectures.

    \item We demonstrate substantial high-resolution memory savings and physical evaluation across embedded processors and neural accelerators.
\end{enumerate}

\begin{figure}[t]
\centering
\includegraphics[width=\linewidth]
{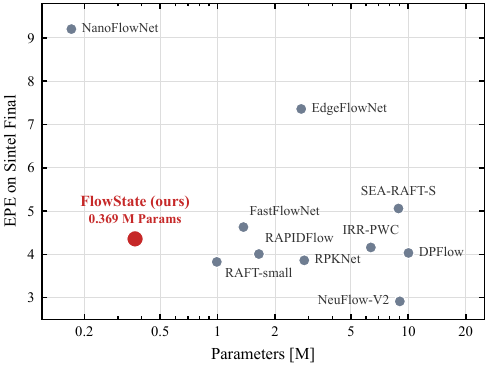}
\caption{\textbf{Accuracy versus model size.} Sintel Final EPE versus parameter count for the methods in Table~\ref{tab:bench}; marker shape denotes training data.}
\label{fig:params_accuracy}
\end{figure}

%% file: sec/relatedwork_v2.tex
\section{Related Work}

\textbf{Iterative optical flow.}
Optical flow has long been estimated through repeated refinement, from pyramidal and cascaded networks to modern recurrent decoders \cite{fs_add_spynet,fs_add_flownet2,fs_add_liteflownet,fs_new_pwc}. IRR-PWC reuses a learned correction network across refinement steps, while Devon uses the preceding displacement to guide deformable matching \cite{fs_new_irr,fs_new_devon}. RAFT combines flow-guided correlation retrieval with a learned recurrent hidden state \cite{fs_new_raft}. Subsequent methods investigate multiscale refinement, recurrent updates, global motion aggregation, and compact correspondence representations \cite{morimitsu2024rapidflow,wang2024searaft,morimitsu2024rpknet,morimitsu2025dpflow,fs_add_msraftplus,fs_add_gma,fs_add_flowformer}. Beyond optical flow, RingNav explores task-specific geometric memory for visual heading estimation \cite{rajyaguru2026ringnav}. FlowState applies this broader idea to dense motion, using displacement both as the carried state and to guide correspondence retrieval.

\paragraph{Efficient correspondence and refinement.}
Existing approaches reduce optical-flow costs through lightweight networks, shared updates, and efficient multiscale processing \cite{fs_fastflow,morimitsu2024rapidflow,morimitsu2024rpknet,fs_new_neuflow}. Other methods improve correspondence and refinement through restricted or dilated cost volumes, global matching, and large-kernel motion processing \cite{fs_new_pwc,fs_dcvnet,fs_add_vcn,fs_add_gmflow,fs_add_skflow}. More recently, Briedis \etal~\cite{fs_new_briedis} develop memory-efficient exact flow-indexed correlation sampling, ReCoVEr removes explicit cost volumes at inference through training \cite{fs_new_recover}, and WAFT replaces cost volumes with high-resolution feature warping \cite{fs_add_waft}. FlowState instead interpolates a bounded, nonuniform correlation bank at locations determined by the current displacement. This retains motion-directed retrieval while replacing dynamic spatial sampling with fixed-shape operations.

\paragraph{Optical flow on embedded hardware.}
Recent methods bring optical flow to resource-constrained processors and neural accelerators. NeuFlow-V2 demonstrates efficient inference on Jetson Orin Nano, while DIFT adapts iterative flow estimation to a Snapdragon accelerator \cite{fs_new_neuflow,fs_new_dift}. Other approaches target microcontrollers and Edge TPUs \cite{fs_new_nanoflow,raju2024edgeflownet}, while MCUFlowNet highlights the importance of peak activation memory \cite{fs_new_mcu}. For accelerator deployment, TinyFlow replaces flow-dependent sampling with fixed-offset matching to enable execution as a static INT8 graph \cite{fs_new_tinyflow}. FlowState instead preserves queries around the evolving displacement using fixed-shape operations. We evaluate the resulting operator compatibility and execution costs on embedded hardware.

%% file: sec/methodv2.tex
\section{Method}
\label{sec:method}

FlowState uses the current displacement as the only evolving decoder state and uses it to determine where correspondence evidence is retrieved. This avoids carrying a separate learned hidden representation while preserving motion-directed refinement. We first describe the compact update network, then the structured correspondence bank and reader, followed by upsampling and adaptation to existing optical-flow architectures.

\begin{figure}[t]
\centering
\includegraphics[width=\linewidth]
{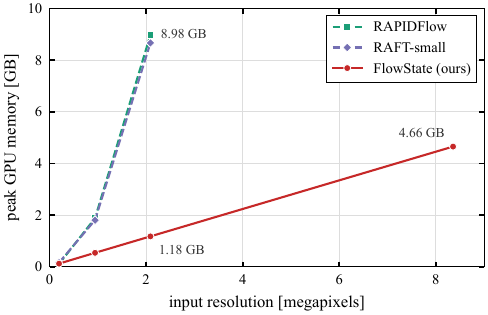}
\caption{\textbf{Peak GPU memory versus input resolution.}
FlowState's memory advantage increases with resolution. At
$1088\times1920$, it uses $7.6\times$ less memory than RAPIDFlow
and $7.4\times$ less than RAFT-small. At $2176\times3840$,
FlowState completes inference while both baselines exceed the
available 24-GB GPU memory.}
\label{fig:resolution_scaling}
\end{figure}

\subsection{Flow as State and Compact Updates}
\label{sec:geometric_state}

Given two images $I_1$ and $I_2$, a shared encoder extracts 128-channel matching features $F_1^\ell,F_2^\ell$ at strides $\ell\in\{32,16,8\}$. The encoder uses a $7\times7$ stride-4 stem, followed by a weight-shared NeXt1D stage applied three times at successive strides, and a shared $1\times1$ projection to 128 channels. Further encoder details are provided in the supplementary material.

Features from the first image also provide fixed inputs to the decoder. At each level, a $1\times1$ projection produces a 128-channel tensor, split into a 64-channel input feature and a 64-channel context feature:
\begin{equation}
\begin{aligned}
[\tilde{s}^\ell,\tilde{c}^\ell] &= P^\ell(F_1^\ell),\\
s^\ell &= \tanh(\tilde{s}^\ell),\qquad
c^\ell = \operatorname{ReLU}(\tilde{c}^\ell).
\end{aligned}
\end{equation}
Both features are computed once per level and reused throughout refinement.

At iteration $k$, the current displacement $u_k^\ell$ determines the correspondence scores $q_k^\ell$ retrieved from the bank $B^\ell$. The displacement and retrieved scores are encoded into a motion feature $m_k^\ell$, which is combined with the fixed inputs to predict a flow correction:
\begin{equation}
\label{eq:flowstate_update}
\begin{aligned}
q_k^\ell &= Q(B^\ell,u_k^\ell),\\
m_k^\ell &= M(u_k^\ell,q_k^\ell),\\
\Delta u_k^\ell &= H_\theta(s^\ell,c^\ell,m_k^\ell),\\
u_{k+1}^\ell &= u_k^\ell+\Delta u_k^\ell.
\end{aligned}
\end{equation}
Displacements are expressed in feature-map coordinates, so a displacement of $(1,1)$ at stride $\ell$ corresponds to $(\ell,\ell)$ pixels in the input image.

The motion encoder processes the two-channel displacement and the 25 correspondence scores separately, then combines them into a 128-channel motion feature. Concatenating this feature with the fixed input and context gives a 256-channel update input. Level-specific BatchNorm and a $1\times1$ projection reduce it to 64 channels, which pass through two NeXt1D blocks. A $\tanh$ activation produces a transient decoder feature $h_k^\ell$, and a lightweight flow head maps it to $\Delta u_k^\ell$. The NeXt1D blocks factorize their $7\times7$ depthwise kernels into $1\times7$ and $7\times1$ filters. Update weights are shared across iterations and pyramid levels, with level-specific normalization. Further motion-encoder and flow-head details are provided in the supplementary material.

Unlike recurrent decoders that carry learned hidden features between updates~\cite{fs_new_raft,wang2024searaft}, FlowState carries only the updated displacement forward. The transient feature $h_k^\ell$ is recomputed at every iteration and discarded after the update.

Flow is initialized to zero at the coarsest level and refined for 4, 4, and 6 iterations at strides 32, 16, and 8, respectively. Between levels, the displacement is bilinearly resized and rescaled to the new feature-map coordinates. During training, the displacement is detached at the start of each iteration, following RAFT~\cite{fs_new_raft}.

\begin{table*}[t]
\centering
\caption{\textbf{Accuracy--resource comparison.} MPI-Sintel training-sequence and FlyingChairs-validation EPE using $384\times512$ network inputs, without Sintel fine-tuning. Parameters and modeled computation are reported in millions and GMAC. C: FlyingChairs; C2: FlyingChairs2; T: FlyingThings3D; $\rightarrow$: sequential training. Black bold values indicate column minima; blue shading and bold text identify FlowState.}
\label{tab:bench}
\scriptsize
\setlength{\tabcolsep}{5pt}
\begin{tabularx}{\textwidth}{@{}ll*{5}{>{\raggedleft\arraybackslash}X}@{}}
\toprule
Method & Training & Params (M) & GMAC & Clean $\downarrow$ & Final $\downarrow$ & Chairs $\downarrow$ \\
\midrule

\multicolumn{7}{c}{\textbf{Optical Flow Methods}} \\
\midrule

IRR-PWC~\cite{fs_new_pwc,fs_new_irr} & C (occ.) & 6.362 & 207.32 & 2.638 & 4.160 & 1.701 \\

RAFT-small~\cite{fs_new_raft} & C$\rightarrow$T & 0.990 & 89.15 & 2.575 & 3.826 & 2.042 \\

SEA-RAFT-S~\cite{wang2024searaft} & TartanAir$\rightarrow$C & 8.883 & 101.83 & 2.437 & 5.060 & \textbf{0.782} \\

RPKNet~\cite{morimitsu2024rpknet} & C & 2.847 & 52.71 & 2.822 & 3.862 & 1.019 \\

DPFlow~\cite{morimitsu2025dpflow} & C & 10.022 & 152.14 & 3.121 & 4.033 & 1.315 \\

\midrule
\multicolumn{7}{c}{\textbf{Edge Optical Flow Methods}} \\
\midrule

RAPIDFlow~\cite{morimitsu2024rapidflow} & C & 1.646 & 21.85 & 2.914 & 4.008 & 1.404 \\

FastFlowNet~\cite{fs_fastflow} & C & 1.366 & 5.39 & 3.646 & 4.631 & 2.358 \\

NeuFlow-V2~\cite{fs_new_neuflow} & T & 9.030 & 46.80 & \textbf{1.653} & \textbf{2.914} & 1.324 \\

EdgeFlowNet~\cite{raju2024edgeflownet} & C2$\rightarrow$T & 2.744 & 8.56 & 6.266 & 7.360 & 3.558 \\

NanoFlowNet~\cite{fs_new_nanoflow} & C2$\rightarrow$T & \textbf{0.171} & \textbf{0.43} & 8.457 & 9.205 & 7.044 \\

\midrule
\rowcolor{FlowStateTint}
\textbf{\textcolor{FlowStateBlue}{FlowState (Ours)}}
& C
& \textcolor{FlowStateBlue}{\textbf{0.369}}
& \textcolor{FlowStateBlue}{\textbf{6.815}}
& \textcolor{FlowStateBlue}{\textbf{3.393}}
& \textcolor{FlowStateBlue}{\textbf{4.358}}
& \textcolor{FlowStateBlue}{\textbf{2.144}} \\

\bottomrule
\end{tabularx}
\end{table*}

\subsection{Structured Motion-Directed Correspondence}
\label{sec:structured_bank}

The current displacement determines where the decoder should look for better matches. Conventional flow-guided methods retrieve matching scores by sampling feature maps or cost volumes at locations that change with the predicted flow. Such operations can be difficult to execute on some edge accelerators~\cite{fs_new_dift,fs_new_tinyflow}. FlowState instead stores matching scores at fixed displacement offsets and uses the current flow to interpolate between them.

For each reference location $x$, we construct a correlation bank:
\begin{equation}
\label{eq:flowstate_bank}
B_{ij}^\ell(x)=
\frac{
\left\langle F_1^\ell(x),
F_2^\ell(x+(\kappa_i^\ell,\kappa_j^\ell))
\right\rangle
}{\sqrt{C}},
\end{equation}
where $\kappa_i^\ell$ and $\kappa_j^\ell$ denote horizontal and vertical displacement offsets, and $C=128$. Feature samples outside the image are set to zero. The bank is computed once per level and contains $G_\ell\in\{19,21,25\}$ displacement offsets per axis at strides 32, 16, and 8, respectively. The offsets are more densely spaced near zero and increasingly separated for larger displacements, with outer radii $R_\ell=12,17,25$ feature-map pixels at the three levels, corresponding to $\pm384,\pm272,\pm200$ input pixels. Exact offset coordinates are provided in the supplementary material.

At each refinement step, the current displacement directs a $5\times5$ correspondence query. Rather than sampling feature maps at changing spatial locations, FlowState interpolates directly between the scores stored in the bank:
\begin{equation}
\label{eq:flowstate_matrix}
q_k^\ell(x)=
(\Phi_k^{h,\ell}(x))^\top
B^\ell(x)\Phi_k^{v,\ell}(x),
\end{equation}
where $B^\ell(x)\in\mathbb{R}^{G_\ell\times G_\ell}$ and $\Phi_k^{h,\ell},\Phi_k^{v,\ell}\in\mathbb{R}^{G_\ell\times5}$ contain the horizontal and vertical interpolation weights for the five query positions around the current displacement. Their product produces the $5\times5$ neighborhood of matching scores centered on the predicted motion.

The reader uses separable linear interpolation. Within the densely sampled region, it reproduces bilinear interpolation; between more widely spaced offsets, it approximates matching scores. This preserves motion-directed correspondence through fixed-shape multiplication and reduction, without flow-indexed spatial gathers. Unlike exact all-pairs correlation sampling~\cite{fs_new_briedis}, the bank uses a bounded displacement range and approximates scores between stored offsets. For $N_\ell$ reference locations, it stores $N_\ell G_\ell^2$ scores, giving linear storage growth with image area for a fixed number of offsets. The complete interpolation definition and boundary conventions are provided in the supplementary material.

\subsection{Upsampling and Training}
\label{sec:upsampling}

The final displacement is reconstructed at input resolution using a learned $3\times3$ upsampler. It predicts weights for the nine neighboring coarse flow vectors using a 16-channel image embedding and a 16-channel projection of the final transient decoder feature. The weights sum to one but are not constrained to be nonnegative, allowing more flexible flow reconstruction. The precise weight construction and boundary handling are provided in the supplementary material.

Training uses an $L_1$ sequence loss over all 14 predictions from the three pyramid levels, with prediction $i$ weighted by $\gamma^{N-i-1}$, where $N=14$ and $\gamma=0.8$, following RAFT~\cite{fs_new_raft}. Predictions at stride 8 use the learned upsampler at every iteration, while predictions at coarser levels are bilinearly upsampled. The loss is evaluated at the full ground-truth resolution, excluding pixels whose ground-truth flow magnitude exceeds 400 pixels. Input preprocessing, data augmentation, optimization settings, and checkpoint selection are provided in the supplementary material.

\begin{table}[t]
\centering
\caption{\textbf{Effect of removing learned recurrent history.} State reduction measures carried decoder state at stride 8. $\Delta$EPE is flow-only minus recurrent; negative values indicate lower error.}
\label{tab:state}
\small
\setlength{\tabcolsep}{2.2pt}
\renewcommand{\arraystretch}{1.05}
\begin{tabular*}{\columnwidth}{@{\extracolsep{\fill}}lrrrr@{}}
\toprule
Decoder & State reduction & $\Delta$Clean & $\Delta$Final & $\Delta$Chairs \\
& ($\times$) & (px) & (px) & (px) \\
\midrule
FlowState & 33$\times$ & \textbf{-0.118} & +0.011 & +0.051 \\
RAPIDFlow & 33$\times$ & -0.053 & -0.039 & +0.086 \\
RAFT-small & 49$\times$ & +0.243 & +0.355 & +0.135 \\
SEA-RAFT-S & \textbf{65$\times$} & +0.001 & \textbf{-0.225} & +0.034 \\
RPKNet & 33$\times$ & +0.016 & +0.081 & \textbf{-0.022} \\
DPFlow & \textbf{65$\times$} & -0.004 & +0.003 & -0.007 \\
\bottomrule
\end{tabular*}
\end{table}

\subsection{Frugal Refinement Across Architectures}
\label{sec:decoder_transfer}

We investigate learned-state reduction across six decoder families, including the FlowState reference decoder, and adapt the compact design to five existing architectures: RAPIDFlow \cite{morimitsu2024rapidflow}, RAFT-small \cite{fs_new_raft}, RPKNet \cite{morimitsu2024rpknet}, SEA-RAFT-S \cite{wang2024searaft}, and DPFlow \cite{morimitsu2025dpflow}.

To distinguish state reduction from other efficiency changes, we consider four modular interventions. We apply these interventions cumulatively, in the order below. For each host architecture, we retain its encoder, except for outputs used only to initialize learned hidden state. We also retain its refinement schedule and training loss:

\begin{enumerate}
    \item \textbf{Flow-only state (S):}
    Reinitialize the hidden input from fixed context at each iteration rather than carrying learned history forward, retaining only the evolving displacement.

    \item \textbf{Simplified update (SLIM):}
    Remove hidden-state pathways and recurrent gates where present, retaining a feed-forward correction network.

    \item \textbf{Compact updates (CMP):}
    Replace the motion encoder and flow head with compact components adapted to each decoder.

    \item \textbf{Structured correspondence and operator conversion (SCR):}
    Replace the host's correlation lookup with the structured bank and reader, adapting displacement ranges, pyramid layouts, and channel interfaces. A learned projection $1\times1$ matches correspondence channels, while host-specific normalization, activation, and upsampling substitutions support graph export.
\end{enumerate}

The resulting models retain each host's overall refinement architecture rather than replacing it with the complete FlowState decoder. In SCR, correspondence replacement is accompanied by operator substitutions for graph export, so accuracy and resource changes reflect both changes. All five exported ONNX graphs contain no \texttt{GridSample} or flow-indexed \texttt{Gather} operations. We evaluate hardware execution separately.

FlowState uses RAPIDFlow's three-level pyramid and NeXt1D update blocks as its starting point, replacing its hidden-state pathways, correlation lookup, motion encoder, flow head, and upsampler with the components described above. These components are jointly optimized as one model. The four-stage conversion evaluates how the same design principles transfer to other decoder architectures.
We evaluate both in Sec.~\ref{sec:experiments}.

%% file: sec/experiments.tex
\section{Experiments}
\label{sec:experiments}

We evaluate FlowState's accuracy and resource use, then examine how memory scales with input resolution. We next investigate the roles of flow as the carried decoder state and as the guide for correspondence retrieval. Finally, we test whether the compact refinement design transfers to existing architectures and evaluate its execution on embedded hardware.

\subsection{Experimental Setup}
\label{sec:exp_setup}

We train FlowState and its controlled variants on FlyingChairs for 25 epochs. We evaluate on FlyingChairs validation and the MPI-Sintel Clean and Final training sequences, without Sintel fine-tuning. Both input frames are resized directly to $384\times512$ using bilinear interpolation, without preserving aspect ratio. FlyingChairs frames already have this resolution. The predicted flow is bilinearly resized to the original ground-truth resolution, with its horizontal and vertical components scaled by $W_{\mathrm{gt}}/512$ and $H_{\mathrm{gt}}/384$, respectively. Endpoint error (EPE) is averaged over valid pixels within each image pair and then across pairs. Training and evaluation details are provided in the supplementary material.

We report parameter counts, multiply-accumulate operations (GMAC), carried decoder state, and peak allocated GPU memory. Carried-state storage is measured from the FP32 tensors retained between updates at stride 8, excluding model weights. Peak allocated memory is measured for complete-model, batch-one FP32 inference on an RTX A5000, including model weights and input tensors.

\subsection{Accuracy and Model Efficiency}
\label{sec:exp_comparison}

Table~\ref{tab:bench} and Fig.~\ref{fig:params_accuracy} show that FlowState achieves competitive Sintel accuracy with a compact model; Fig.~\ref{fig:qualitative} shows qualitative examples. With $0.369$M parameters, it is the smallest evaluated model to achieve below 5 EPE on both Clean and Final. The smaller NanoFlowNet checkpoint, in contrast, has substantially higher errors on both splits.

Compared with the released Chairs-trained RAPIDFlow checkpoint, FlowState uses $77.6\%$ fewer parameters and $68.8\%$ fewer GMAC, with Clean/Final EPE increases of $0.479/0.350$ pixels. NeuFlow-V2 achieves lower absolute error but requires approximately $24.5\times$ more parameters and $6.9\times$ the computation.

Parameter count and GMAC, however, do not capture the memory needed to store correspondence as resolution increases.

\subsection{Resolution Scaling}
\label{sec:exp_resolution}

\begin{table}[t]
\centering
\caption{\textbf{Recurrent-state and correspondence ablations.} EPE in pixels; lower is better. The first block compares recurrent refinement with and without learned history; the second reports independent FlowState ablations.}
\label{tab:ablation}
\small
\setlength{\tabcolsep}{2.5pt}
\renewcommand{\arraystretch}{1.08}
\begin{tabularx}{\columnwidth}{@{}>{\raggedright\arraybackslash}Xrrr@{}}
\toprule
Configuration & Clean $\downarrow$ & Final $\downarrow$ & Chairs $\downarrow$ \\
\midrule
\multicolumn{4}{@{}l}{\textit{Recurrent refinement}} \\
With learned history & 3.466 & \textbf{4.305} & \textbf{2.053} \\
Flow-only state & \textbf{3.348} & 4.316 & 2.104 \\
\midrule
\multicolumn{4}{@{}l}{\textit{FlowState ablations}} \\
Reference & \textbf{3.393} & 4.358 & 2.144 \\
$-$ Motion-directed matching & 4.223 & 5.020 & 2.559 \\
$+$ Jittered read locations & 4.947 & 5.800 & 3.043 \\
Learned state/address & 4.120 & 4.888 & 2.833 \\
$+$ Learned recurrent history & 3.513 & \textbf{4.356} & \textbf{2.120} \\
\bottomrule
\end{tabularx}
\end{table}

Figure~\ref{fig:resolution_scaling} shows how peak memory changes with input resolution. At $384\times512$, RAPIDFlow uses slightly less memory than FlowState (104.8 versus 117.2 MiB). The comparison reverses at $512\times512$, and the gap grows with resolution. At $736\times1280$, FlowState requires $3.5\times$ less memory, increasing to $7.6\times$ at $1088\times1920$ (1123.8 versus 8566.7 MiB). At $2176\times3840$, FlowState completes inference using 4440.0 MiB (4.66 GB), while RAPIDFlow and RAFT-small exceed the available 24 GB of GPU memory.

To isolate the contribution of structured correspondence, we replace FlowState's reader with conventional all-pairs correlation while keeping the rest of the model unchanged. At $1088\times1920$, this increases peak memory from 1267.6 to 8698.3 MiB, a $6.9\times$ increase. This comparison shows that the memory savings come not only from the compact model but also from the structured correspondence representation.

The memory advantage, however, does not guarantee accuracy at larger input scales. On Sintel Clean, EPE increases from 2.740 at native resolution to 6.680 at four times the input scale. Thus, maintaining accuracy as resolution increases remains an important challenge alongside memory reduction. Full scale-dependent accuracy results are provided in the supplementary material.


\input{sec/fig4/figure4}

\subsection{Flow as State and Correspondence Address}
\label{sec:exp_recurrent_history}

We first test whether iterative refinement requires learned recurrent history. For each decoder, we reset the hidden input to fixed context at every update, while retaining its refinement and correspondence mechanisms. As shown in Table~\ref{tab:state}, this reduces carried decoder state by $33$--$65\times$ across all six decoders. Accuracy changes remain small in most cases. RAFT-small shows the largest increases, at 0.243/0.355/0.135 pixels on Clean/Final/Chairs, whereas SEA-RAFT-S improves Final EPE by 0.225 pixels. For RAPIDFlow, the reset also removes \texttt{upnet\_layer}. These reductions concern the state carried between updates, not total inference memory.

\begin{table}[!b]
\centering
\caption{\textbf{Progressive refinement across five optical-flow decoders.} Stages are cumulative, ending with the complete SCR conversion; every row is relative to the original host. Params and GMAC give percentage reductions; positive $\Delta$EPE indicates higher error.}
\label{tab:compact_transfer}
\footnotesize
\setlength{\tabcolsep}{2.5pt}
\renewcommand{\arraystretch}{1.05}
\begin{tabular*}{\columnwidth}{@{\extracolsep{\fill}}lrrrr@{}}
\toprule
Stage & $\Delta$Clean & $\Delta$Final & Params $\downarrow$ & GMAC $\downarrow$ \\
& (px) & (px) & (\%) & (\%) \\
\midrule
\multicolumn{5}{c}{\textbf{RAFT-small}~\cite{fs_new_raft}}\\
\cmidrule(lr){1-5}
S    & +0.26 & +0.48 & 0.0  & 0.0 \\
SLIM & +0.20 & +0.55 & 51.6 & 52.3 \\
CMP  & +0.30 & +0.40 & 66.9 & 68.3 \\
SCR  & +0.32 & +0.47 & 66.3 & 69.0 \\
\midrule
\multicolumn{5}{c}{\textbf{RPKNet}~\cite{morimitsu2024rpknet}}\\
\cmidrule(lr){1-5}
S    & -0.04 & +0.01 & 0.0  & 0.0 \\
SLIM & +0.05 & +0.08 & 19.6 & 14.9 \\
CMP  & +0.42 & +0.44 & 51.1 & 42.4 \\
SCR  & +0.55 & +0.49 & 55.8 & 46.7 \\
\midrule
\multicolumn{5}{c}{\textbf{SEA-RAFT-S}~\cite{wang2024searaft}}\\
\cmidrule(lr){1-5}
S    & +0.02 & -0.02 & 0.0  & 0.0 \\
SLIM & +0.04 & +0.07 & 1.7  & 1.9 \\
CMP  & +0.18 & +0.35 & 13.8 & 15.6 \\
SCR  & +0.38 & -0.09 & 18.3 & 12.6 \\
\midrule
\multicolumn{5}{c}{\textbf{DPFlow}~\cite{morimitsu2025dpflow}}\\
\cmidrule(lr){1-5}
S    & -0.01 & +0.05 & 0.0  & 0.0 \\
SLIM & +0.00 & +0.26 & 10.9 & 11.5 \\
CMP  & +0.07 & +0.36 & 21.3 & 22.5 \\
SCR  & +0.81 & +1.13 & 25.5 & 27.3 \\
\midrule
\multicolumn{5}{c}{\textbf{RAPIDFlow}~\cite{morimitsu2024rapidflow}}\\
\cmidrule(lr){1-5}
S    & -0.03 & -0.07 & 4.7  & 1.4 \\
SLIM & +0.03 & 0.00  & 4.9  & 1.7 \\
CMP  & +0.60 & +0.47 & 59.4 & 68.0 \\
SCR  & +1.88 & +1.32 & 67.8 & 70.2 \\
\bottomrule
\end{tabular*}
\end{table}

We next examine whether displacement must also guide correspondence retrieval. Table~\ref{tab:ablation} compares recurrent refinement with and without learned history, followed by independent ablations of FlowState. Removing motion-directed matching increases Clean EPE from 3.393 to 4.223, while perturbing query locations increases it further to 4.947. The latter adds independent integer offsets sampled uniformly from $[-4,4]^2$ feature-level pixels to each read location at every iteration, during both training and evaluation. Only the read locations are perturbed; the carried flow remains unchanged. The model without motion-directed matching has 404k parameters, compared with 369k for FlowState, so its accuracy loss is not explained by a smaller parameter count.

The same dependence on motion-directed retrieval appears across other decoder architectures. Replacing flow-guided lookup with fixed correspondence retrieval increases Clean EPE by 0.46--0.91 pixels across FlowState, RAFT-small, SEA-RAFT-S, and RPKNet, in both recurrent and flow-only settings. All paired 95\% confidence intervals exclude zero. These fixed-read variants also use learned $1\times1$ projections, so the accuracy loss cannot be attributed to a smaller parameter budget.

The remaining ablations further distinguish the contributions of state and correspondence. Replacing geometric state and addressing with learned representations degrades all three metrics, although this intervention changes three components and does not isolate the effect of an individual representation. Adding learned recurrent history to FlowState also provides no consistent improvement: Clean EPE increases from 3.393 to 3.513, while Final and Chairs improve only slightly.

A separate test-time intervention on a frozen flow-only model further isolates the role of correspondence addressing. Applying a smooth, pair-specific perturbation with mean magnitude four input pixels to the correspondence read address increases Clean EPE from 3.001 to 7.100. Applying the same perturbation to the flow supplied to the update block gives 4.448, while applying it once to the carried flow gives 3.049. Thus, perturbing where correspondence evidence is retrieved has a substantially greater effect than perturbing the carried motion estimate.

Together, these results show that displacement serves two connected roles: it carries the current motion estimate between updates and determines where the decoder retrieves correspondence evidence for refinement.



\subsection{Frugal Refinement Across Architectures}
\label{sec:exp_transfer}

Can the same refinement recipe that makes FlowState compact also reduce the cost of existing optical-flow architectures? We investigate this by applying the four stages defined in Sec.~\ref{sec:decoder_transfer} to five established decoders: RAFT-small, RPKNet, SEA-RAFT-S, DPFlow, and RAPIDFlow. Implementation details are provided in the supplementary material.

Table~\ref{tab:compact_transfer} shows the effect of applying these changes in sequence. Within each architecture, the first row applies S, and each subsequent row adds the next stage, ending with the complete SCR conversion.

\begin{table*}[t]
\centering
\caption{\textbf{Embedded and mobile inference.} INT8 inference at $384\times512$ on 209 every-fifth pairs of the MPI-Sintel training split. We report Clean/Final EPE and median end-to-end latency (ms); weights denote INT8 model size.}
\label{tab:edge}
\scriptsize
\setlength{\tabcolsep}{2.5pt}
\begin{tabular*}{\textwidth}{@{\extracolsep{\fill}}lr*{5}{rrr}@{}}
\toprule
& Weights & \multicolumn{3}{c}{Raspberry Pi 5 (CPU)} & \multicolumn{3}{c}{Jetson Orin NX} & \multicolumn{3}{c}{Coral Edge TPU} & \multicolumn{3}{c}{Pi 5 + Hailo-8} & \multicolumn{3}{c}{iPhone 16} \\
\cmidrule(lr){3-5}\cmidrule(lr){6-8}\cmidrule(lr){9-11}\cmidrule(lr){12-14}\cmidrule(lr){15-17}
Method & (MB) & Clean & Final & ms & Clean & Final & ms & Clean & Final & ms & Clean & Final & ms & Clean & Final & ms \\
\midrule
EdgeFlowNet & 2.74 & 6.46 & 7.90 & 317.2 & 6.45 & 7.90 & 20.8 & 6.13 & 7.47 & 88.1 & 7.28 & 8.53 & 54.6 & 6.05 & 7.52 & 91.0/90.9 \\
RAPIDFlow & 1.65 & 4.43 & 5.45 & 824.8 & 4.42 & 5.43 & -- & \multicolumn{3}{c}{Unsupported} & \multicolumn{3}{c}{Unsupported} & 2.63 & 3.84 & 132.9/132.9 \\
FastFlowNet & 1.37 & 5.34 & 6.31 & 600.1 & 5.21 & 6.05 & 78.7 & \multicolumn{3}{c}{Unsupported} & \multicolumn{3}{c}{Unsupported} & 4.67 & 5.51 & 150.4/150.5 \\
NeuFlow-V2 & 9.03 & \textbf{3.56} & \textbf{4.67} & 787.1 & \textbf{3.54} & \textbf{4.71} & 26.4 & \multicolumn{3}{c}{Unsupported} & \multicolumn{3}{c}{Unsupported} & \textbf{1.80} & \textbf{2.88} & 151.9/152.0 \\
NanoFlowNet & 0.17 & 8.72 & 9.66 & \textbf{35.5} & 8.76 & 9.75 & \textbf{8.7} & 9.04 & 9.67 & \textbf{30.2} & 8.49 & 9.14 & \textbf{16.7} & 8.73 & 9.65 & \textbf{26.4/26.6} \\
\midrule
FlowState (Ours) & 0.37 & 4.70 & 5.79 & 1457.1 & 4.75 & 5.81 & 162.9 & 5.76 & 6.63 & 7354.9 & \textbf{4.43} & \textbf{5.57} & 427.7 & 3.02 & 4.19 & 1360.6/1368.4 \\
\bottomrule
\end{tabular*}
\end{table*}

The final SCR row in each group gives the result of the complete conversion. Across the five architectures, this reduces parameters by 18.3--67.8\% and computation by 12.6--70.2\%. The accuracy cost is relatively small for RAFT-small and RPKNet: RAFT-small reduces its parameters and GMAC by 66.3\% and 69.0\%, with Clean/Final EPE increases of 0.32/0.47 pixels. RPKNet achieves reductions of 55.8\% and 46.7\%, with increases of 0.55/0.49 pixels. These results show that substantial reductions in model size and computation do not necessarily require large losses in flow accuracy.

The other architectures reveal where the trade-off becomes more pronounced. SEA-RAFT-S reduces parameters by 18.3\% and GMAC by 12.6\%, while slightly improving Final EPE by 0.09 pixels, despite a 0.38-pixel increase on Clean. DPFlow incurs larger accuracy increases of 0.81/1.13 pixels, with reductions of 25.5\% and 27.3\%. RAPIDFlow achieves the largest compression, reducing parameters and GMAC by 67.8\% and 70.2\%, but also incurs the largest accuracy increase of 1.88/1.32 pixels. The resulting trade-offs therefore depend on the host architecture, rather than following a uniform accuracy--efficiency relationship.

The conversion also changes which operations are needed for correspondence retrieval. All five exported ONNX graphs avoid \texttt{GridSample} and flow-indexed \texttt{Gather}, replacing dynamic spatial retrieval with fixed-shape operations. This demonstrates that the refinement changes can be exported without relying on flow-dependent spatial sampling. Physical execution of FlowState on embedded hardware is evaluated separately in Sec.~\ref{sec:exp_hardware}.


\subsection{Embedded Execution}
\label{sec:exp_hardware}

We evaluate INT8 deployment on four embedded platforms and an iPhone 16 (Table~\ref{tab:edge}). With only 0.37\,MB of weights, FlowState runs across all five deployment configurations.

End-to-end latency remains the main limitation. FlowState requires 1457.1\,ms per frame on Raspberry Pi 5 and 162.9\,ms on Jetson Orin NX. The Pi 5 + Hailo-8 configuration reduces latency to 427.7\,ms, while Coral requires 7354.9\,ms because the learned upsampler runs on the host CPU and module weights are repeatedly transferred over USB. On iPhone, inference takes approximately 1.36\,s per frame. These results remain slower than the evaluated alternatives, which require 8.7--78.7\,ms on Jetson and 26.4--152.0\,ms on iPhone. Thus, FlowState is currently edge-deployable but not yet latency-competitive.

Importantly, model size and accuracy alone do not guarantee accelerator compatibility. RAPIDFlow, FastFlowNet, and NeuFlow-V2 cannot execute on Coral or Hailo in our tested toolchains because they rely on flow-dependent \texttt{GridSample} operations. FlowState replaces this dynamic correspondence retrieval with fixed-shape operations, allowing it to execute on both accelerators.

The Hailo results further demonstrate this advantage. FlowState achieves an accelerator execution share of 89.2\%, compared with 79.7\% for EdgeFlowNet and 35.4\% for NanoFlowNet. It also obtains the lowest Hailo-8 EPE in Table~\ref{tab:edge} (4.43/5.57). The high accelerator share confirms that most of FlowState's execution is mapped to the device, while its end-to-end latency shows that module scheduling and data movement still impose substantial overhead.

%% file: sec/fig4/figure4.tex
\newlength{\flowqualwidth}\setlength{\flowqualwidth}{\dimexpr(\textwidth-2.6mm)/7\relax}
\providecommand{\flowqualtile}[2]{\begin{tikzpicture}[baseline=(current bounding box.south)]\node[inner sep=0,outer sep=0](t){\includegraphics[width=\flowqualwidth]{#1}};\node[anchor=north west,fill=black,fill opacity=0.55,text opacity=1,text=white,inner sep=0.6pt,font=\fontsize{6.5}{7}\selectfont] at (t.north west){#2};\end{tikzpicture}}
\begin{figure*}[t]\centering\setlength{\tabcolsep}{0pt}\renewcommand{\arraystretch}{0}
\begin{tabular}{@{}p{2.6mm}ccccccc@{}}
 & \makebox[\flowqualwidth][c]{\fontsize{7}{7.5}\selectfont\renewcommand{\arraystretch}{0.85}\begin{tabular}[b]{@{}c@{}}Image\\ \end{tabular}} & \makebox[\flowqualwidth][c]{\fontsize{7}{7.5}\selectfont\renewcommand{\arraystretch}{0.85}\begin{tabular}[b]{@{}c@{}}GT\\ \end{tabular}} & \makebox[\flowqualwidth][c]{\fontsize{7}{7.5}\selectfont\renewcommand{\arraystretch}{0.85}\begin{tabular}[b]{@{}c@{}}RAPIDFlow\\(1.65M)\end{tabular}} & \makebox[\flowqualwidth][c]{\fontsize{7}{7.5}\selectfont\renewcommand{\arraystretch}{0.85}\begin{tabular}[b]{@{}c@{}}EdgeFlowNet\\(2.74M)\end{tabular}} & \makebox[\flowqualwidth][c]{\fontsize{7}{7.5}\selectfont\renewcommand{\arraystretch}{0.85}\begin{tabular}[b]{@{}c@{}}NanoFlowNet\\(0.17M)\end{tabular}} & \makebox[\flowqualwidth][c]{\fontsize{7}{7.5}\selectfont\renewcommand{\arraystretch}{0.85}\begin{tabular}[b]{@{}c@{}}FastFlowNet\\(1.37M)\end{tabular}} & \makebox[\flowqualwidth][c]{\fontsize{7}{7.5}\selectfont\renewcommand{\arraystretch}{0.85}\begin{tabular}[b]{@{}c@{}}FlowState (Ours)\\(0.37M)\end{tabular}} \\[2pt]
\smash{\raisebox{-\dimexpr 0.4258\flowqualwidth+0.4258\flowqualwidth+0.4258\flowqualwidth-0.4258\flowqualwidth\relax}{\parbox[b][\dimexpr 0.4258\flowqualwidth+0.4258\flowqualwidth+0.4258\flowqualwidth\relax][c]{2.6mm}{\centering\rotatebox{90}{\fontsize{7}{7.5}\selectfont\renewcommand{\arraystretch}{0.85}\begin{tabular}{@{}c@{}}FlyingChairs\end{tabular}}}}} & \includegraphics[width=\flowqualwidth]{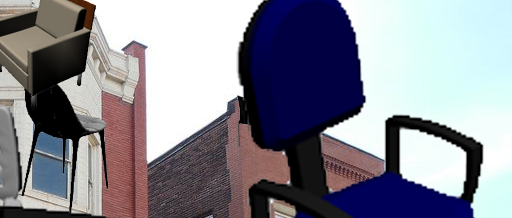} & \includegraphics[width=\flowqualwidth]{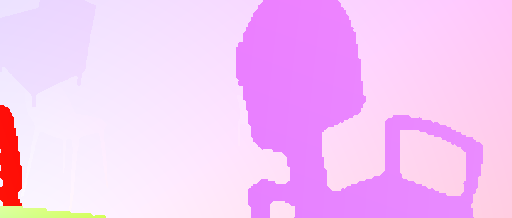} & \flowqualtile{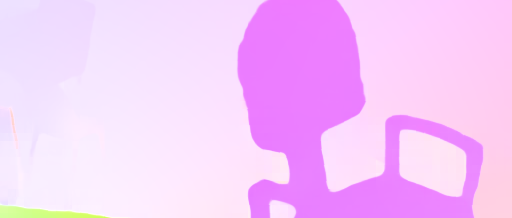}{1.32} & \flowqualtile{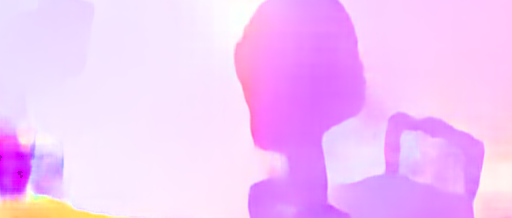}{5.87} & \flowqualtile{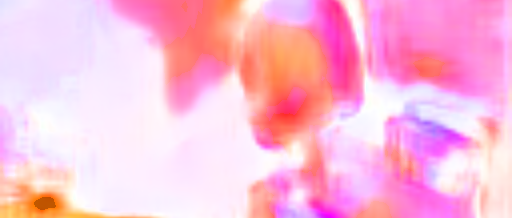}{16.46} & \flowqualtile{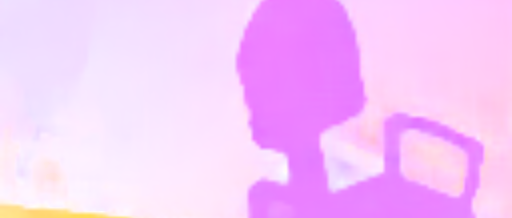}{4.79} & \flowqualtile{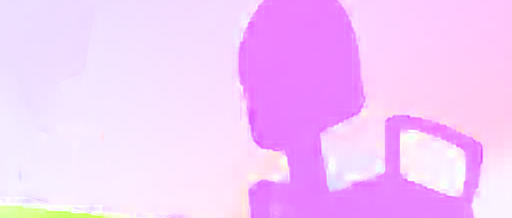}{2.12} \\
 & \includegraphics[width=\flowqualwidth]{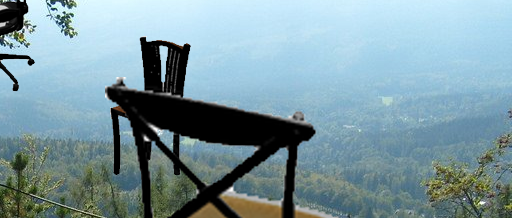} & \includegraphics[width=\flowqualwidth]{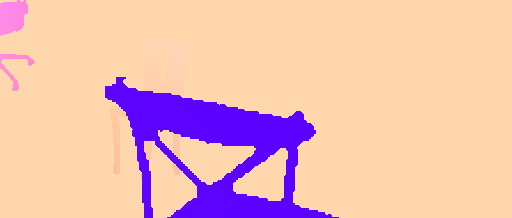} & \flowqualtile{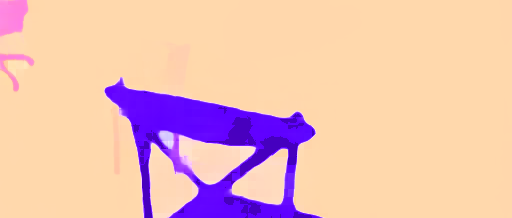}{0.97} & \flowqualtile{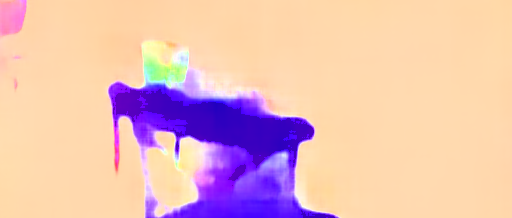}{3.00} & \flowqualtile{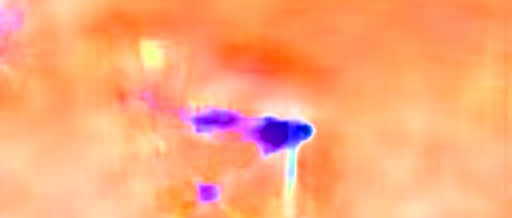}{14.08} & \flowqualtile{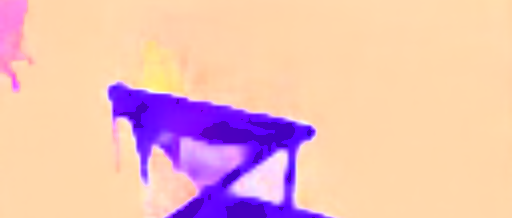}{2.26} & \flowqualtile{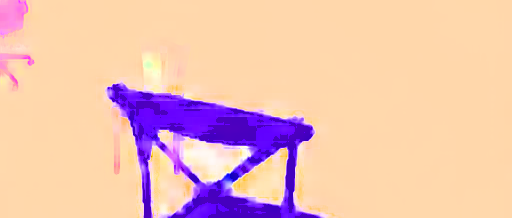}{1.56} \\
 & \includegraphics[width=\flowqualwidth]{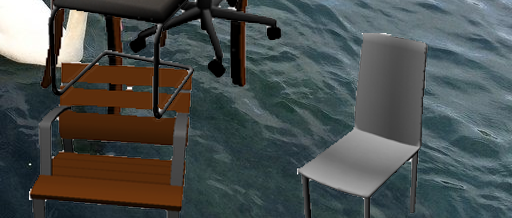} & \includegraphics[width=\flowqualwidth]{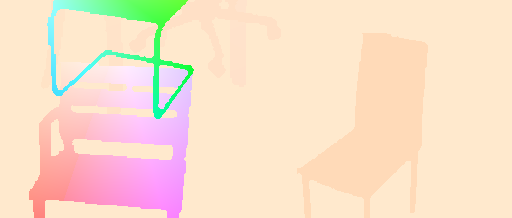} & \flowqualtile{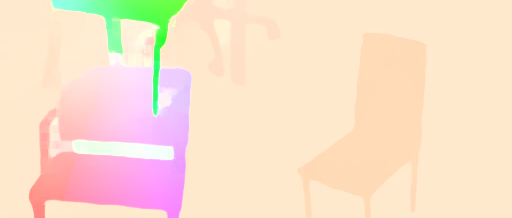}{2.68} & \flowqualtile{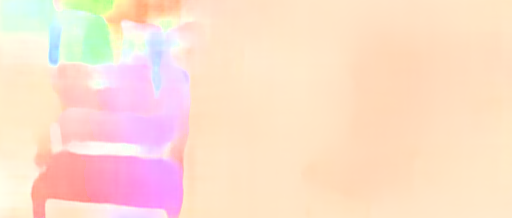}{11.08} & \flowqualtile{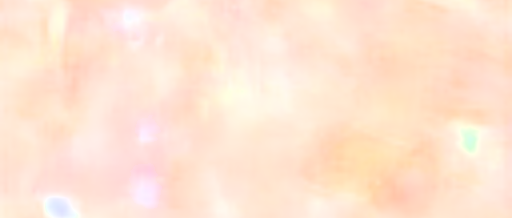}{14.85} & \flowqualtile{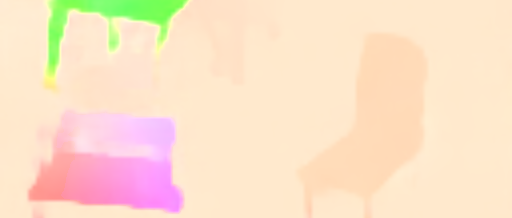}{5.85} & \flowqualtile{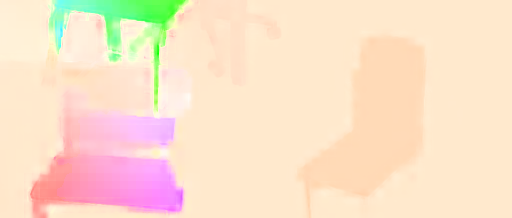}{4.72} \\
\smash{\raisebox{-\dimexpr 0.4258\flowqualwidth+0.4258\flowqualwidth+0.4258\flowqualwidth+0.4258\flowqualwidth-0.4258\flowqualwidth\relax}{\parbox[b][\dimexpr 0.4258\flowqualwidth+0.4258\flowqualwidth+0.4258\flowqualwidth+0.4258\flowqualwidth\relax][c]{2.6mm}{\centering\rotatebox{90}{\fontsize{7}{7.5}\selectfont\renewcommand{\arraystretch}{0.85}\begin{tabular}{@{}c@{}}Sintel Clean\end{tabular}}}}} & \includegraphics[width=\flowqualwidth]{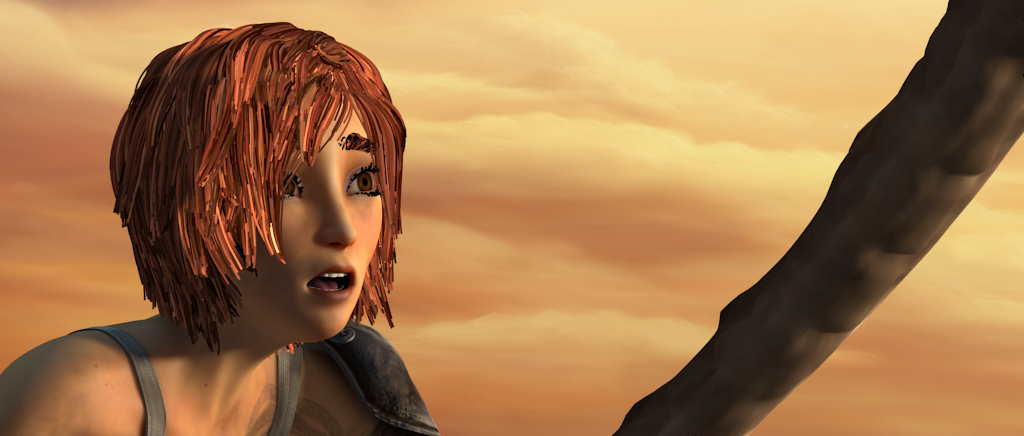} & \includegraphics[width=\flowqualwidth]{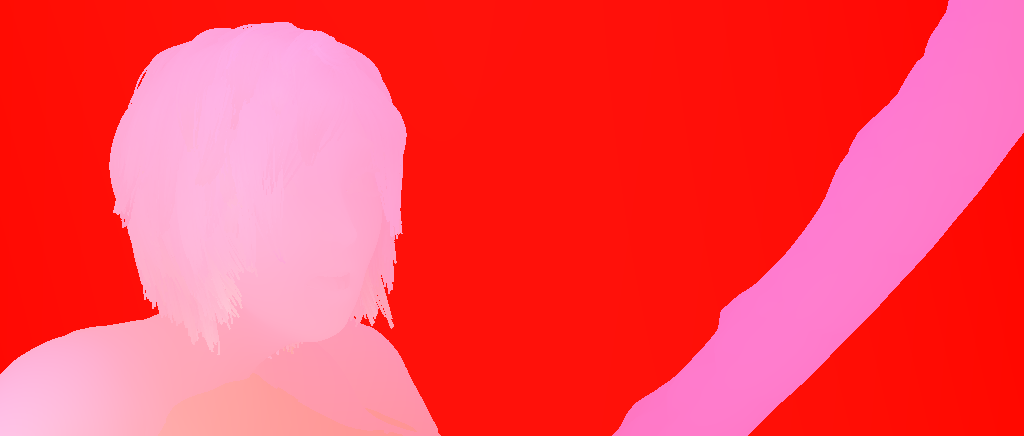} & \flowqualtile{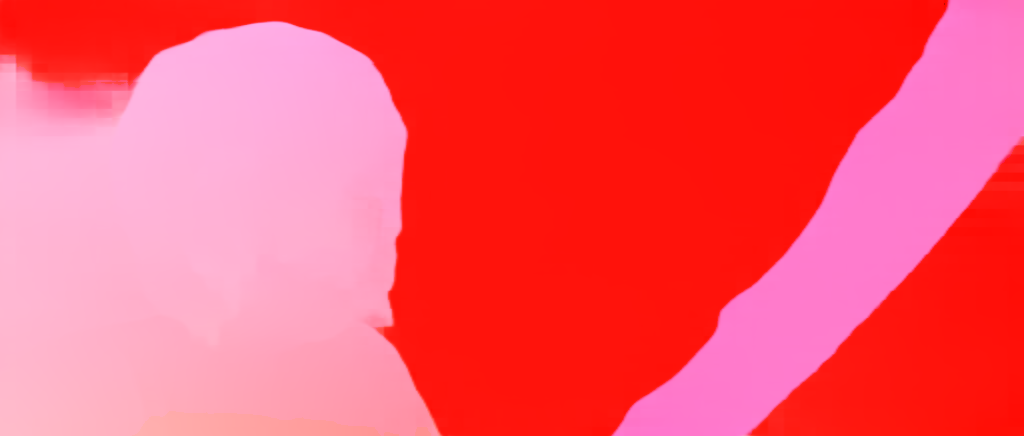}{5.39} & \flowqualtile{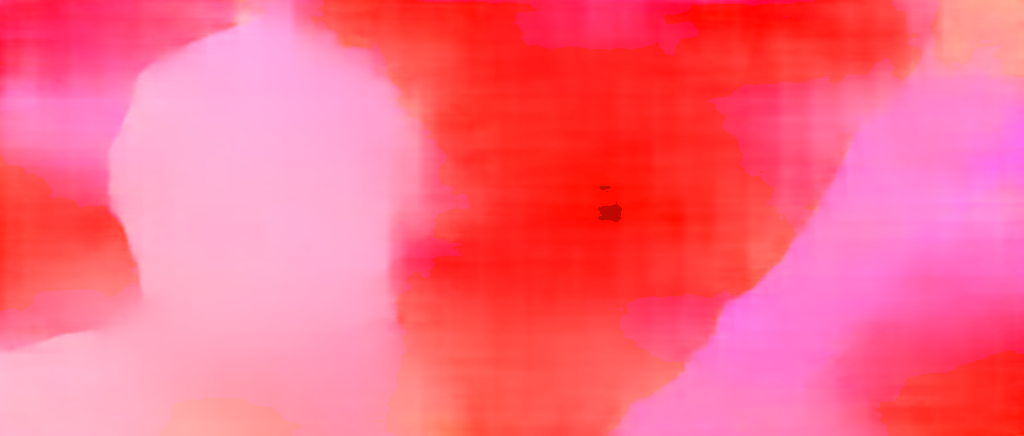}{13.08} & \flowqualtile{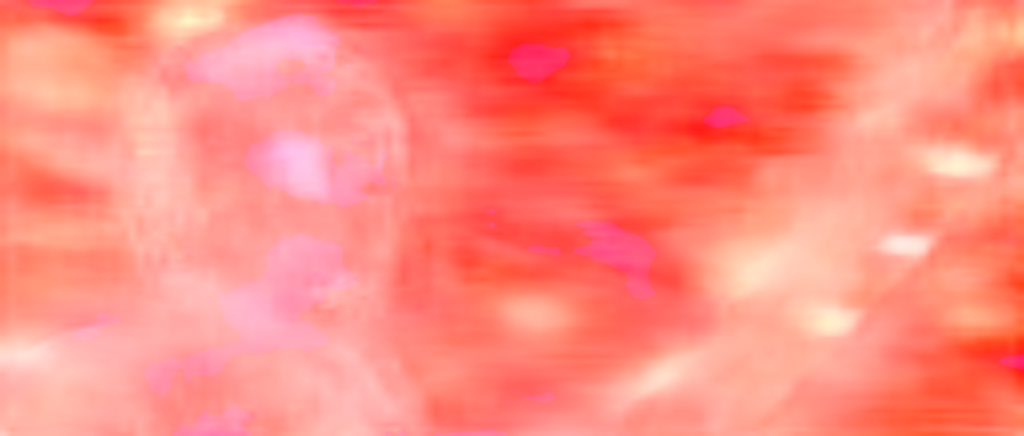}{25.51} & \flowqualtile{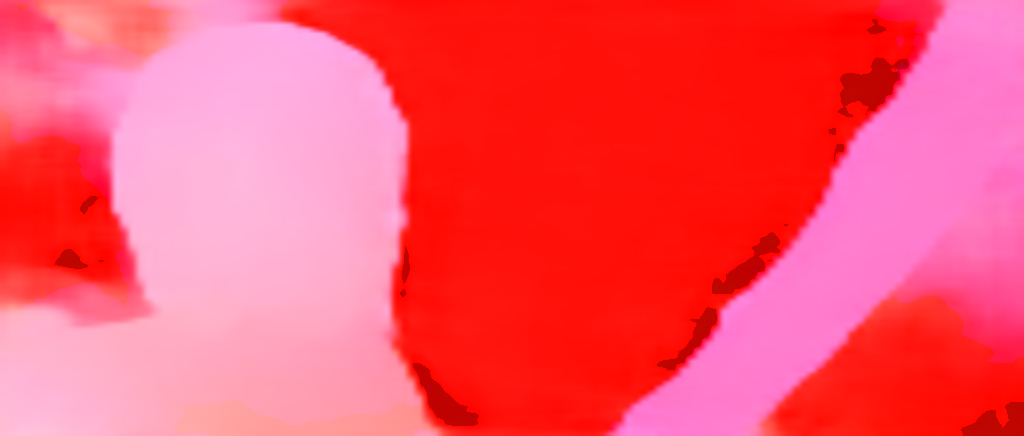}{5.33} & \flowqualtile{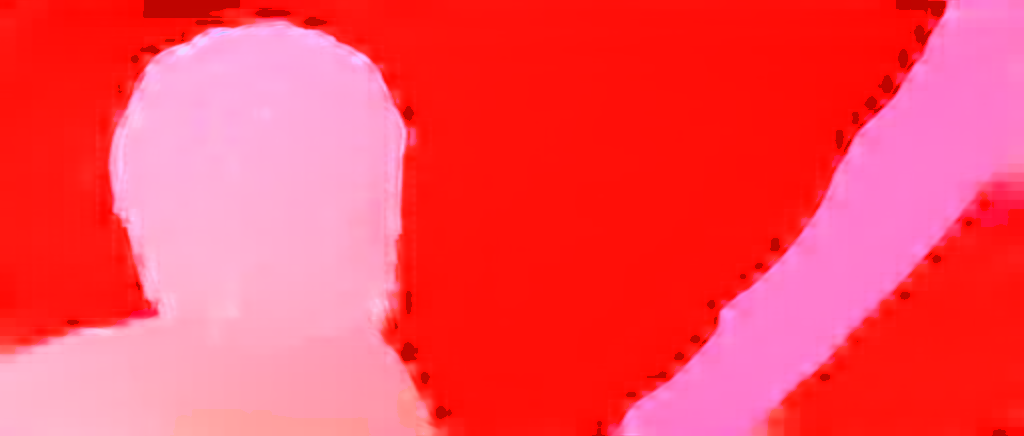}{2.07} \\
 & \includegraphics[width=\flowqualwidth]{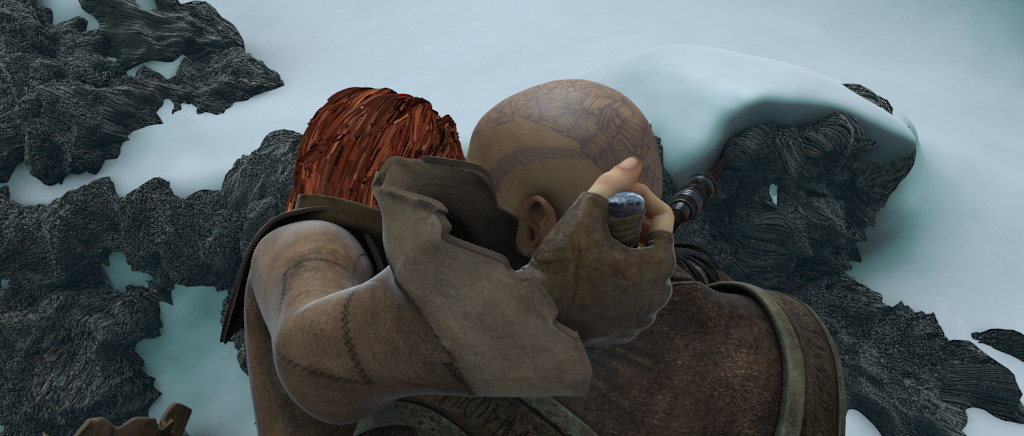} & \includegraphics[width=\flowqualwidth]{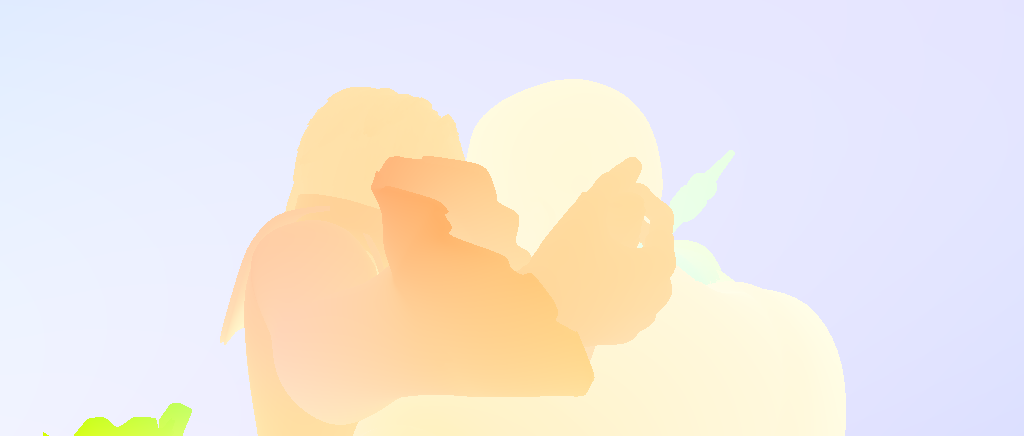} & \flowqualtile{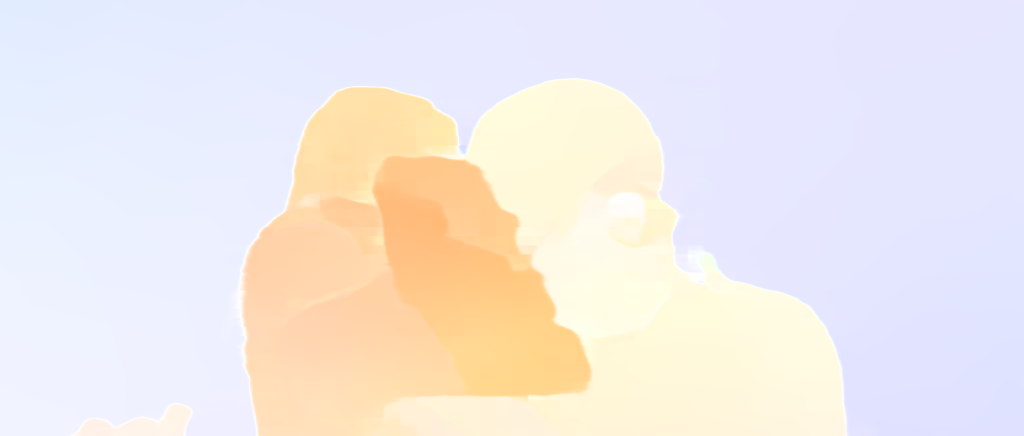}{9.42} & \flowqualtile{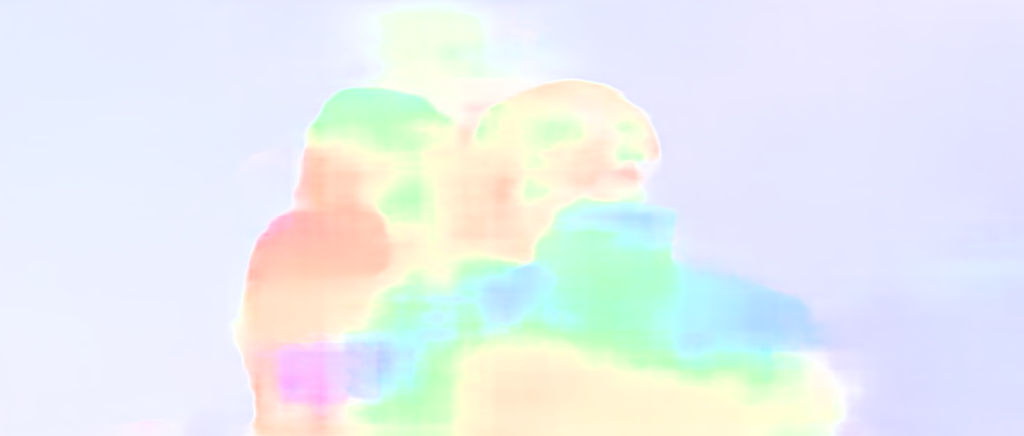}{38.06} & \flowqualtile{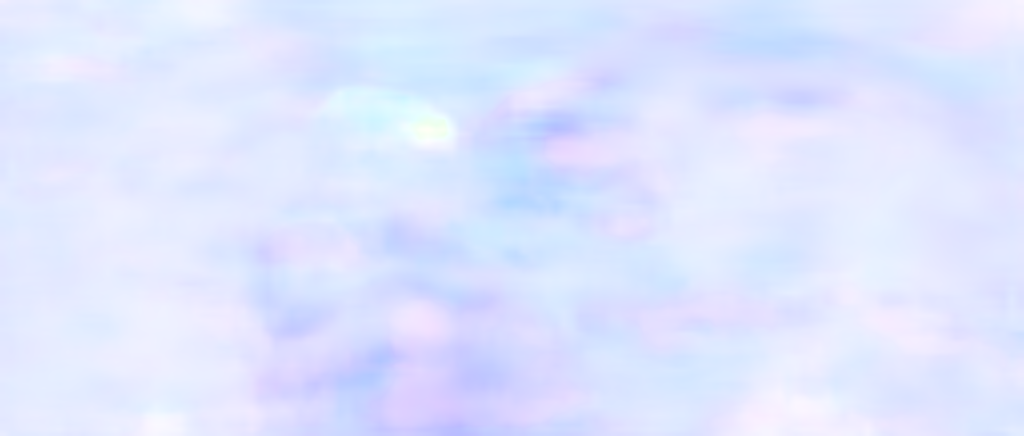}{64.57} & \flowqualtile{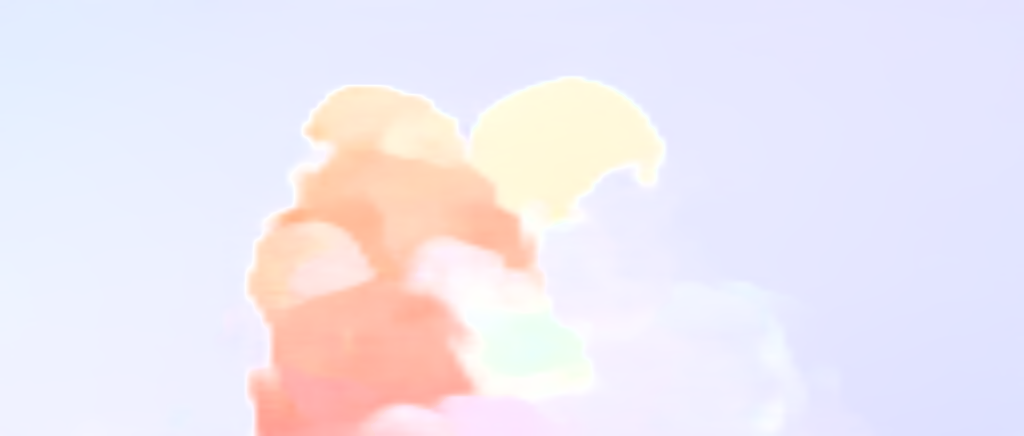}{31.57} & \flowqualtile{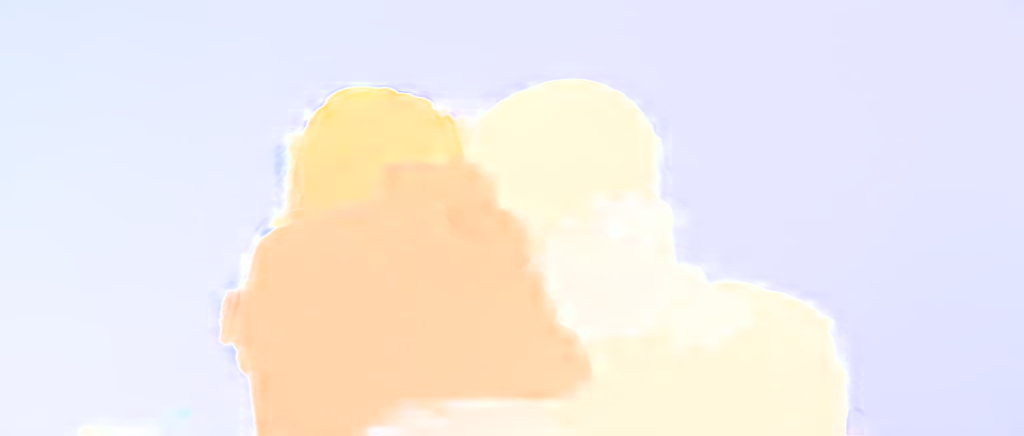}{14.69} \\
 & \includegraphics[width=\flowqualwidth]{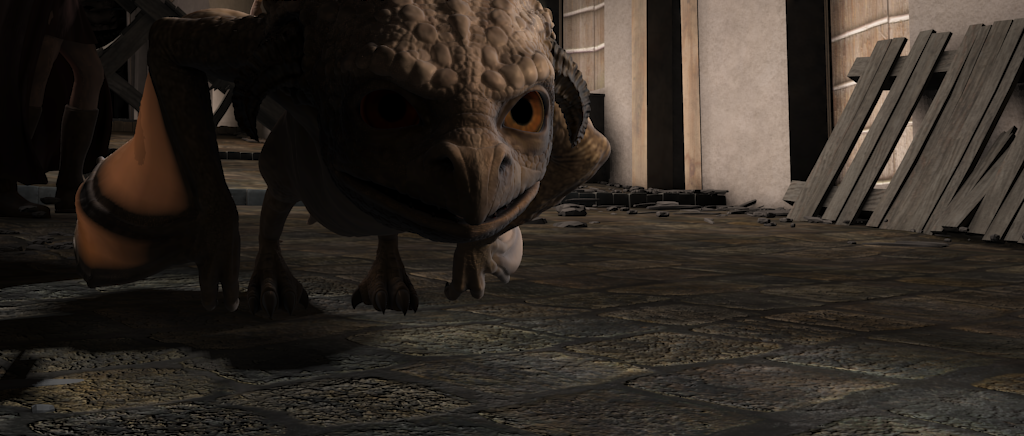} & \includegraphics[width=\flowqualwidth]{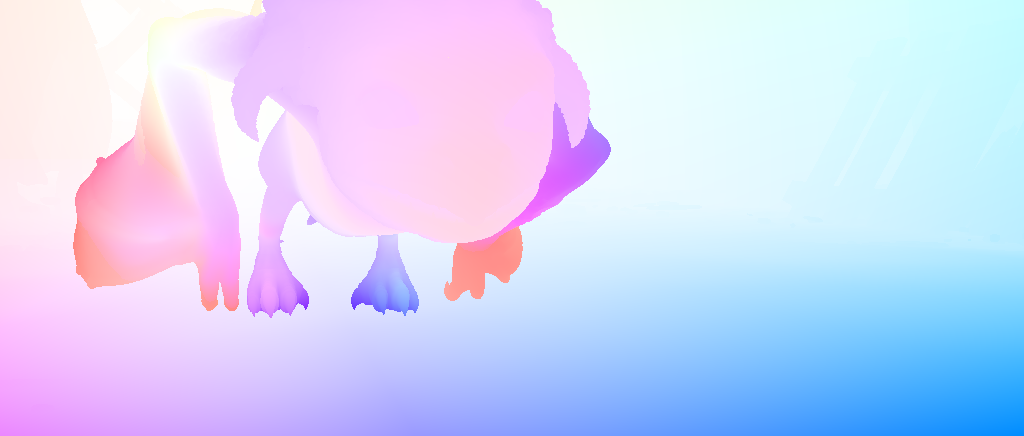} & \flowqualtile{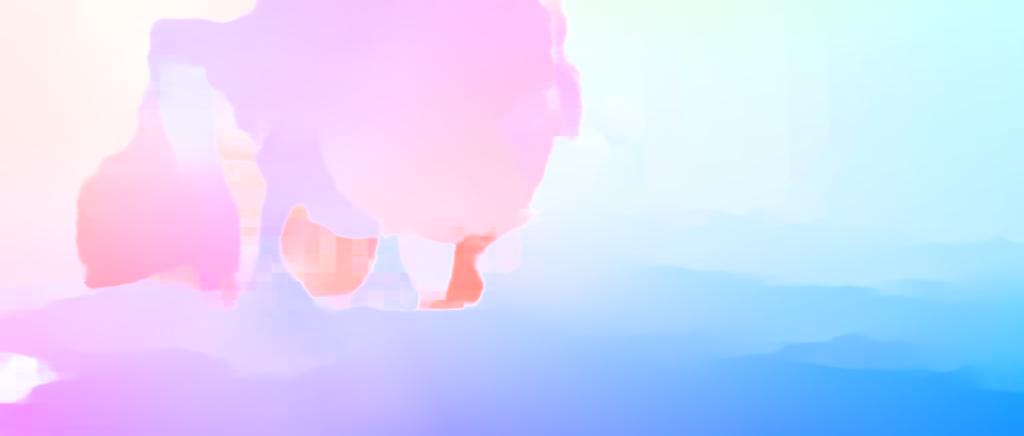}{6.19} & \flowqualtile{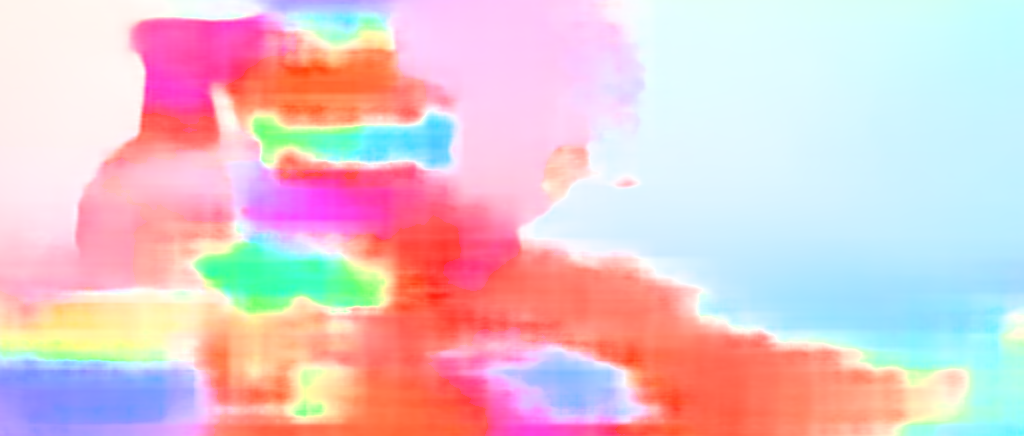}{45.12} & \flowqualtile{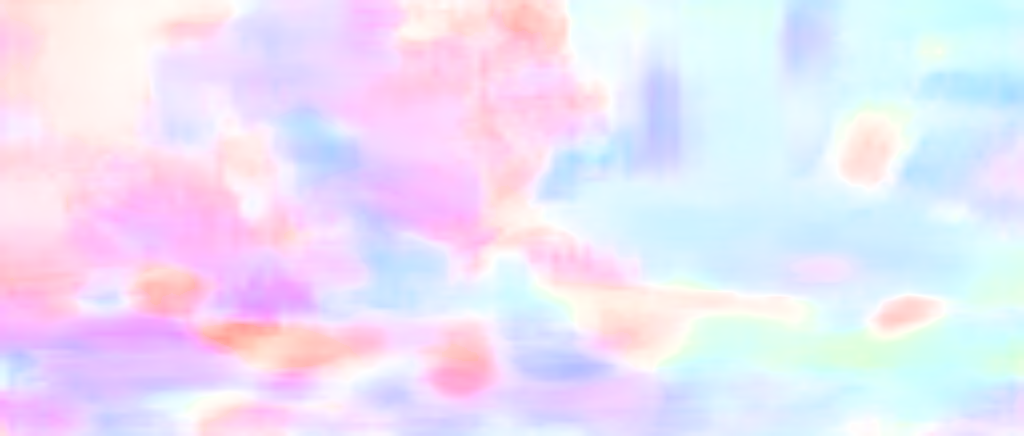}{24.29} & \flowqualtile{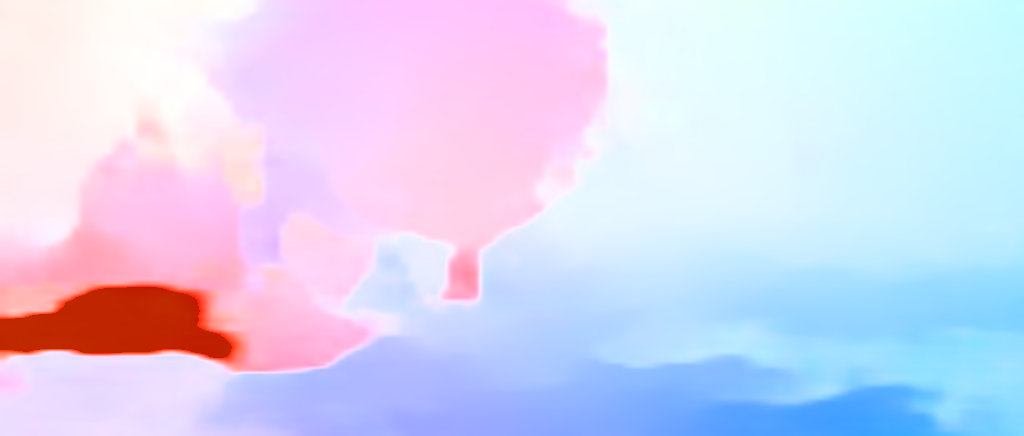}{14.13} & \flowqualtile{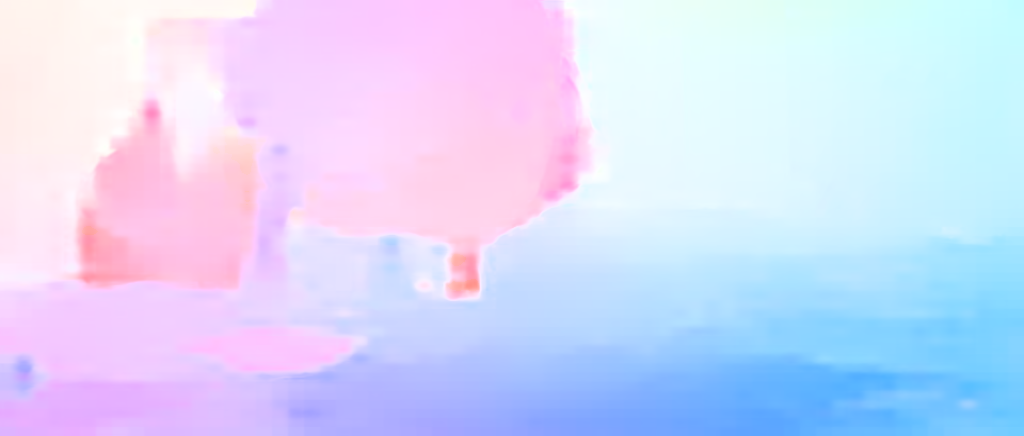}{6.97} \\
 & \includegraphics[width=\flowqualwidth]{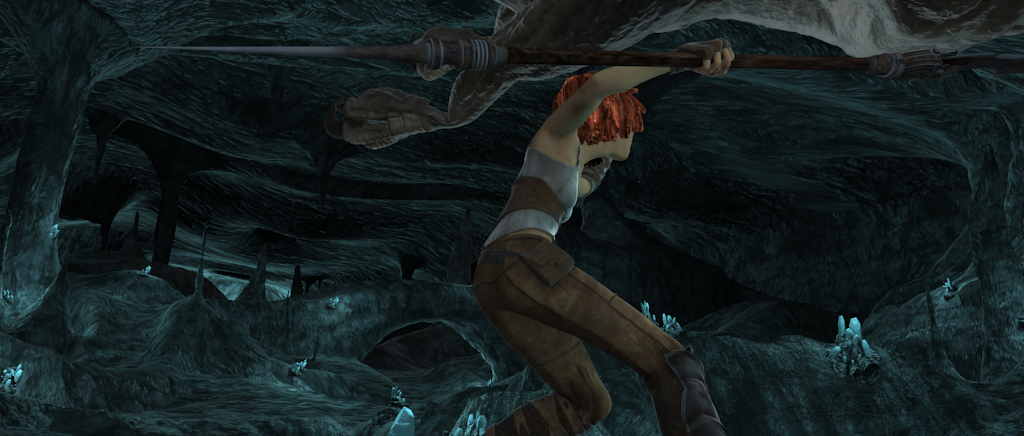} & \includegraphics[width=\flowqualwidth]{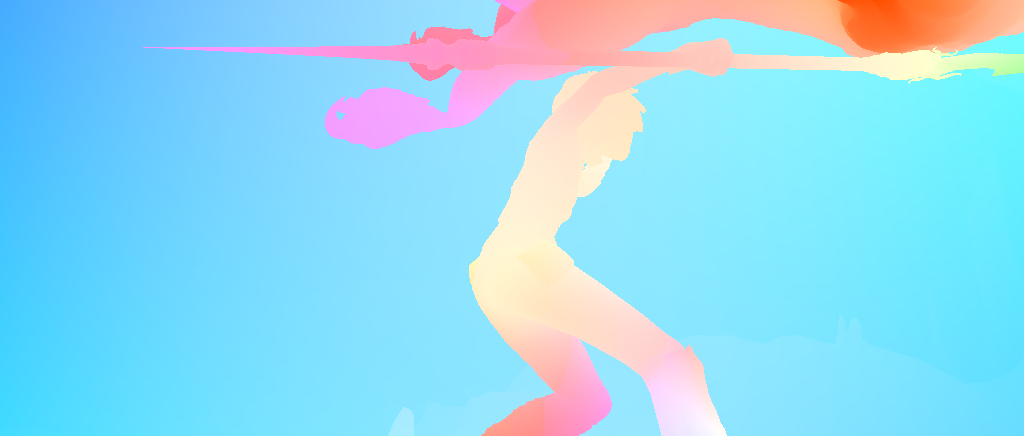} & \flowqualtile{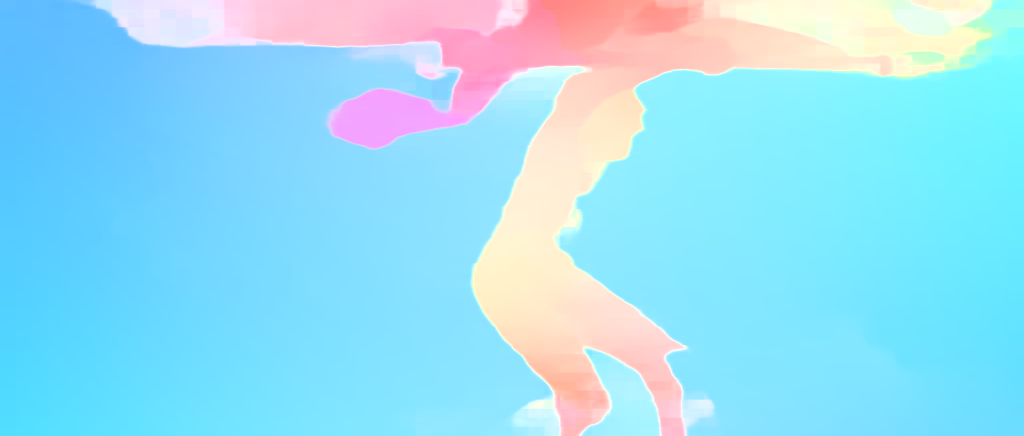}{10.90} & \flowqualtile{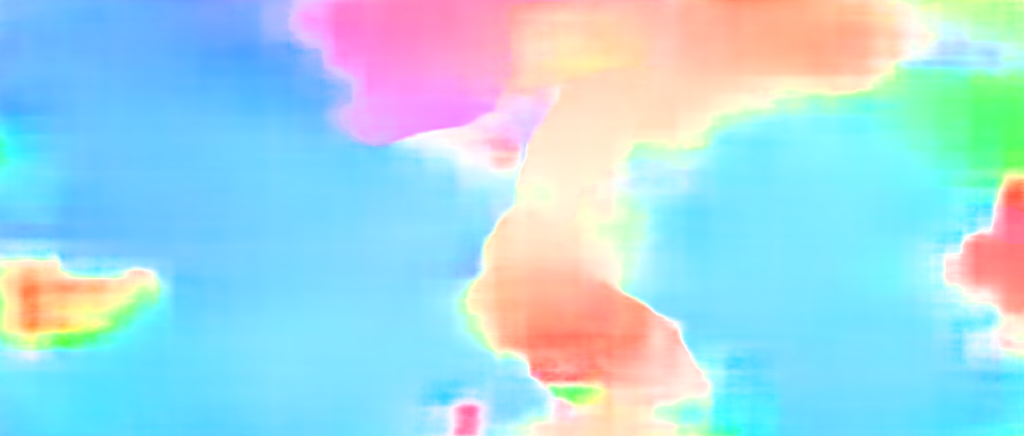}{27.83} & \flowqualtile{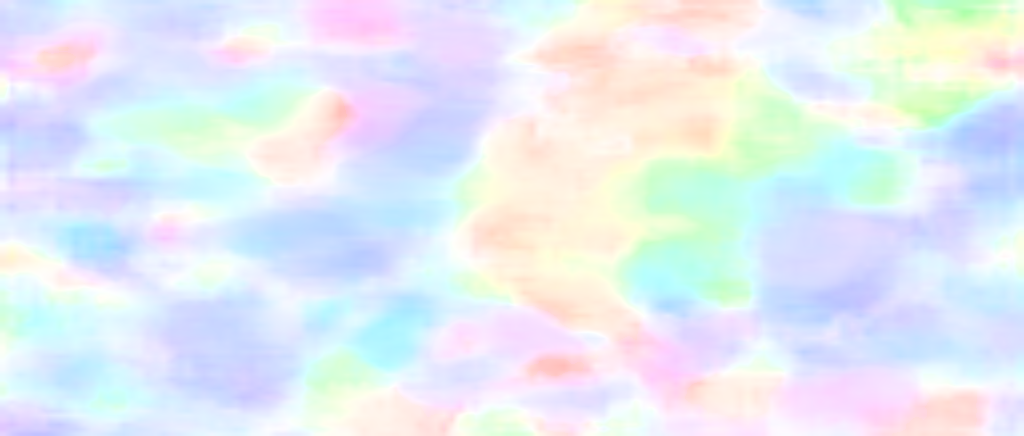}{56.66} & \flowqualtile{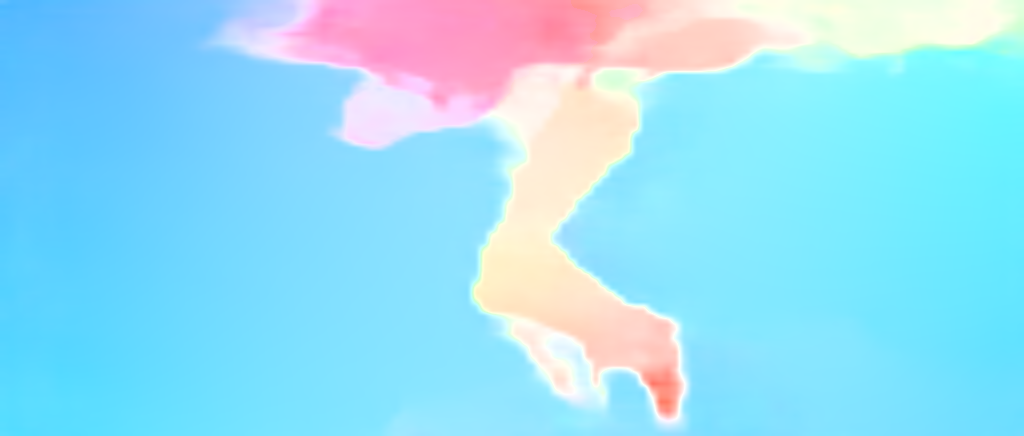}{12.63} & \flowqualtile{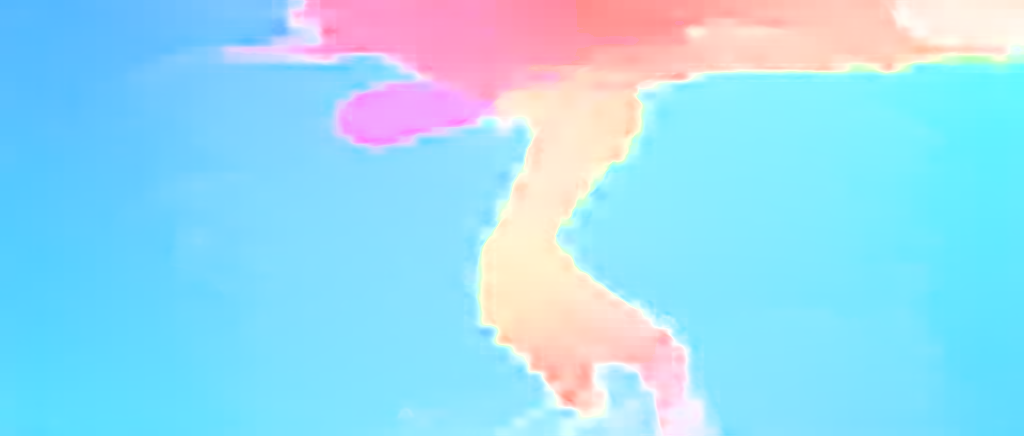}{10.62} \\
\smash{\raisebox{-\dimexpr 0.4258\flowqualwidth+0.4258\flowqualwidth+0.4258\flowqualwidth-0.4258\flowqualwidth\relax}{\parbox[b][\dimexpr 0.4258\flowqualwidth+0.4258\flowqualwidth+0.4258\flowqualwidth\relax][c]{2.6mm}{\centering\rotatebox{90}{\fontsize{7}{7.5}\selectfont\renewcommand{\arraystretch}{0.85}\begin{tabular}{@{}c@{}}Sintel Final\end{tabular}}}}} & \includegraphics[width=\flowqualwidth]{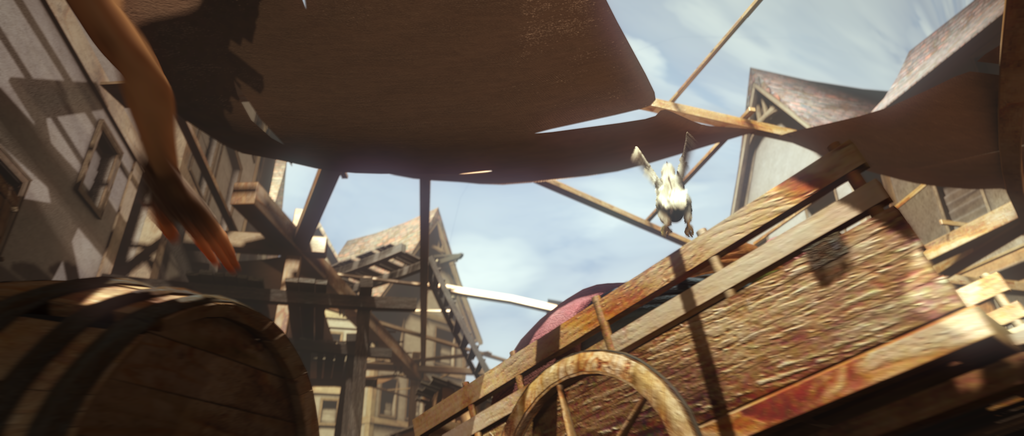} & \includegraphics[width=\flowqualwidth]{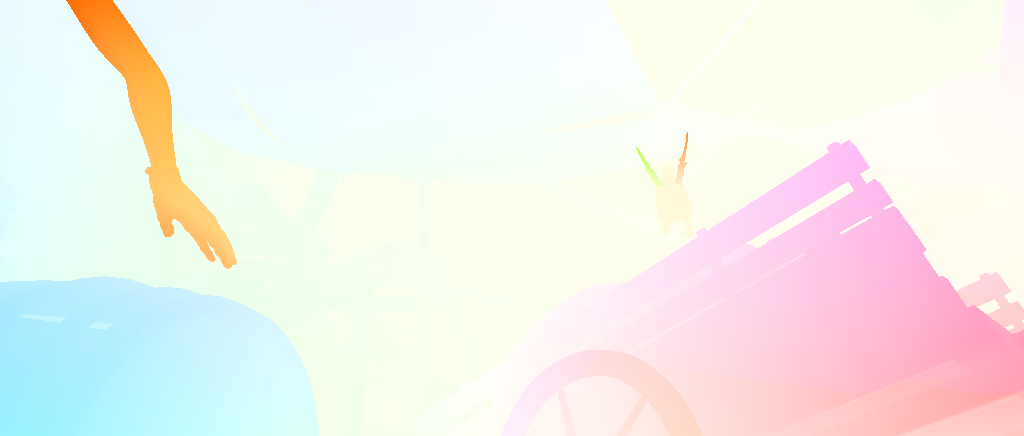} & \flowqualtile{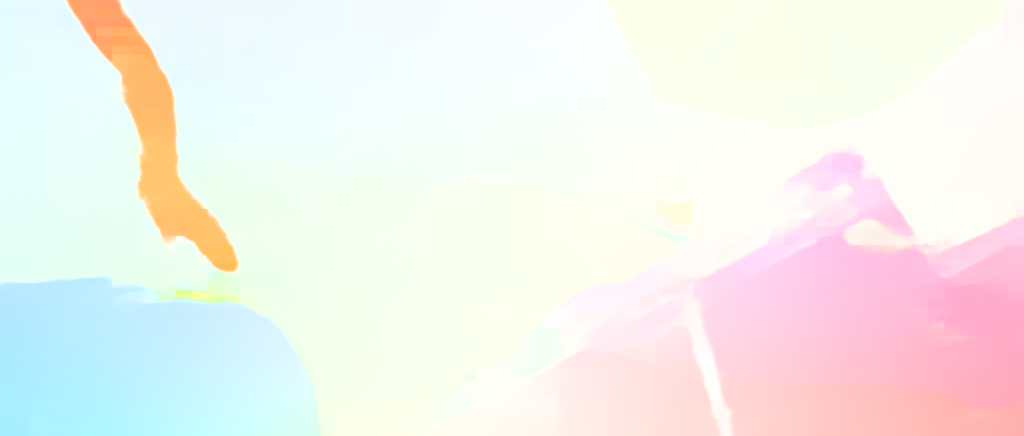}{2.70} & \flowqualtile{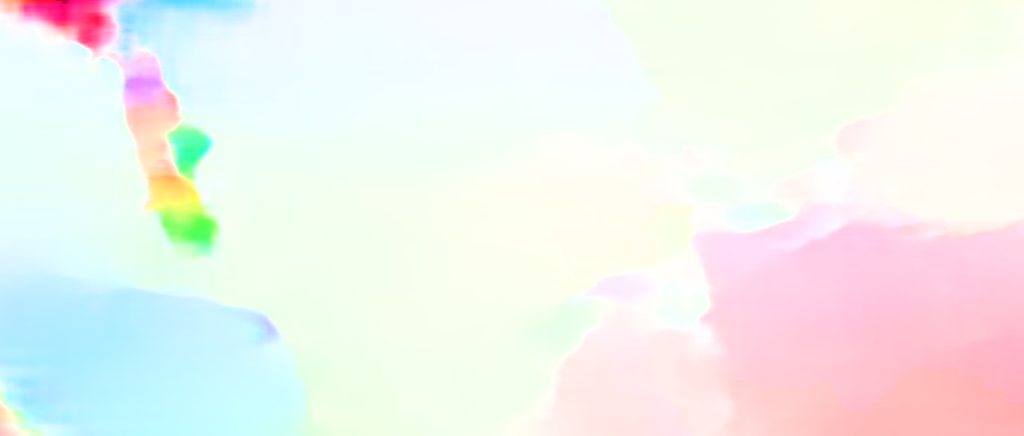}{4.97} & \flowqualtile{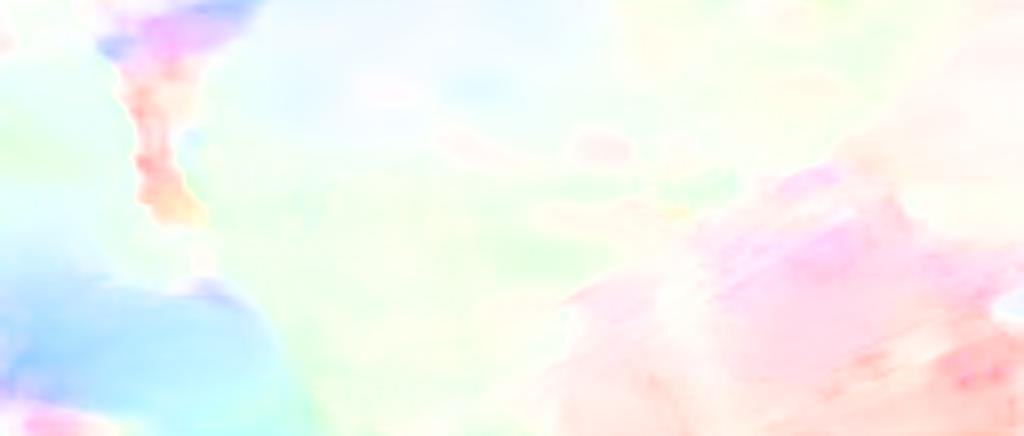}{5.95} & \flowqualtile{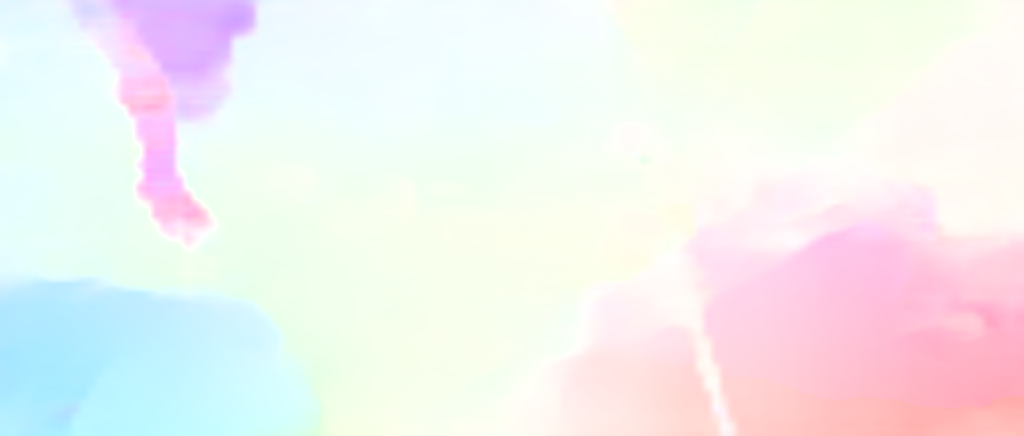}{4.50} & \flowqualtile{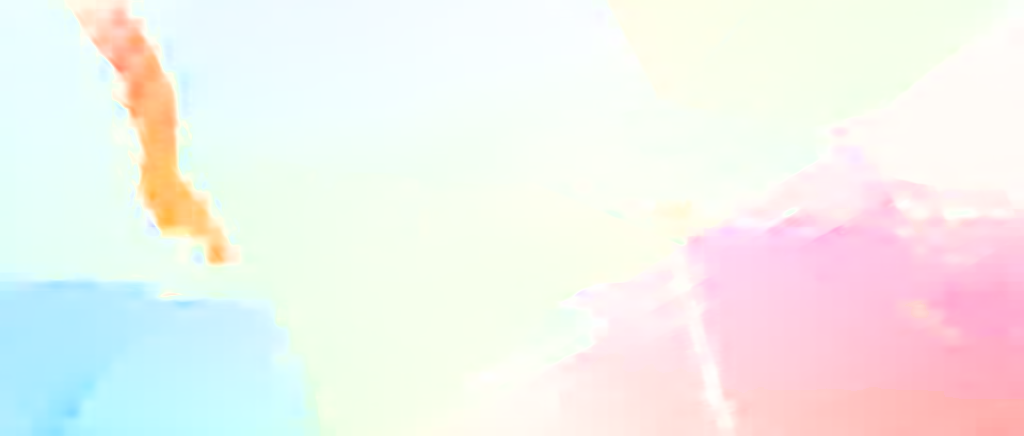}{3.22} \\
 & \includegraphics[width=\flowqualwidth]{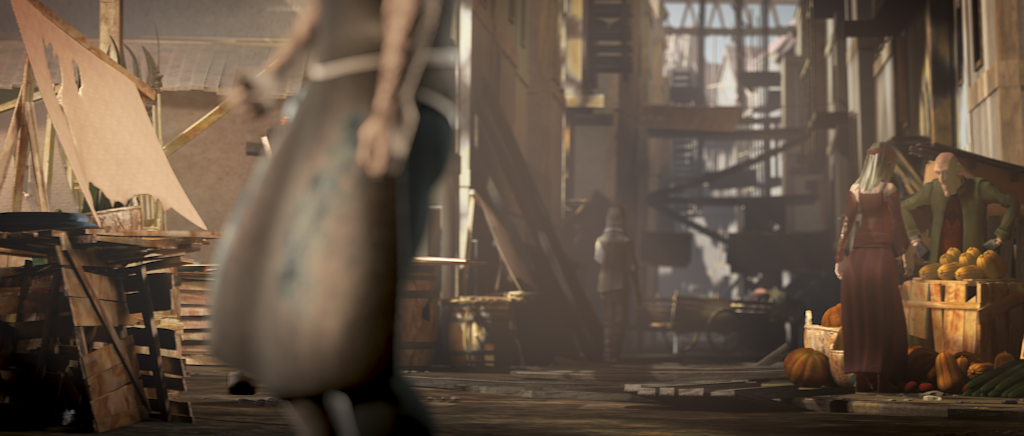} & \includegraphics[width=\flowqualwidth]{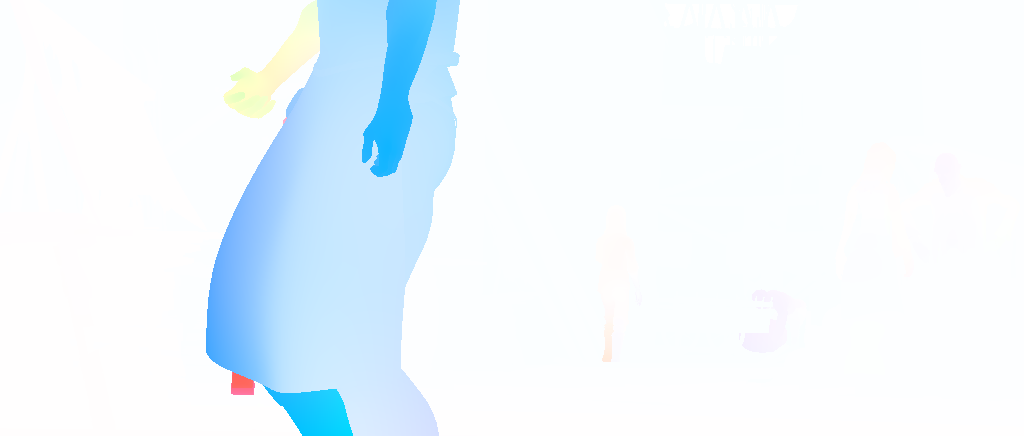} & \flowqualtile{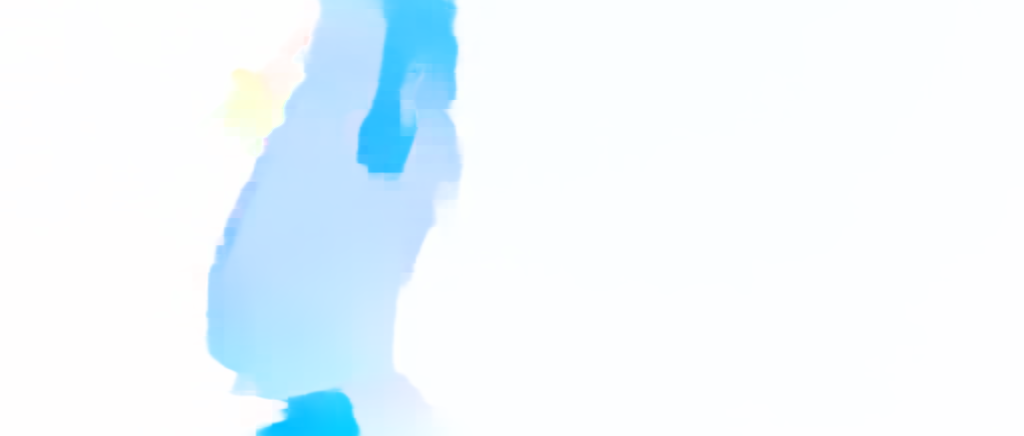}{1.28} & \flowqualtile{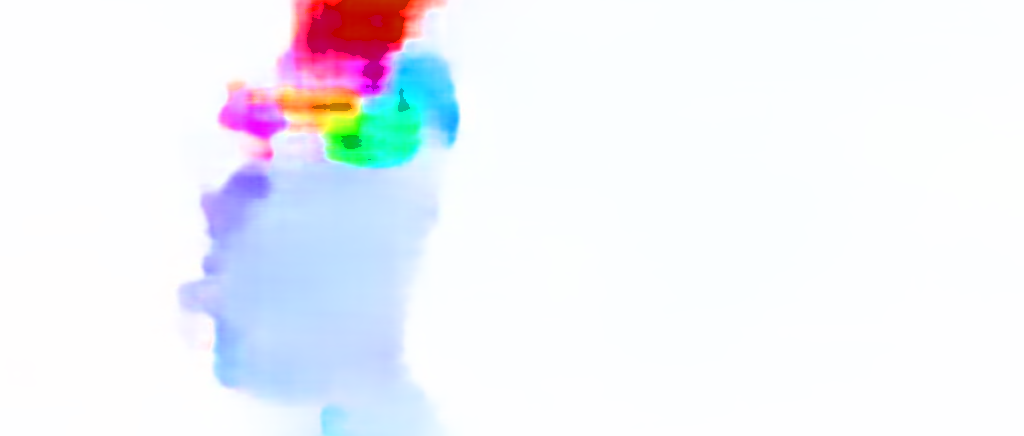}{3.94} & \flowqualtile{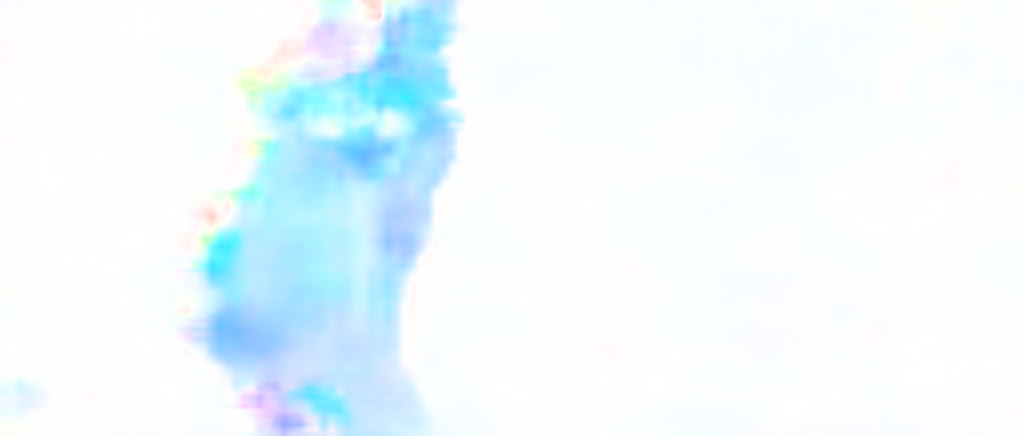}{2.19} & \flowqualtile{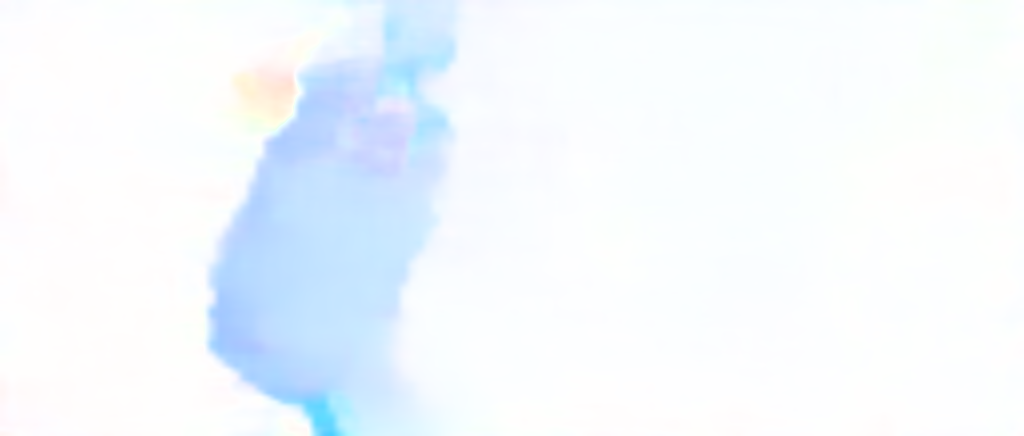}{1.80} & \flowqualtile{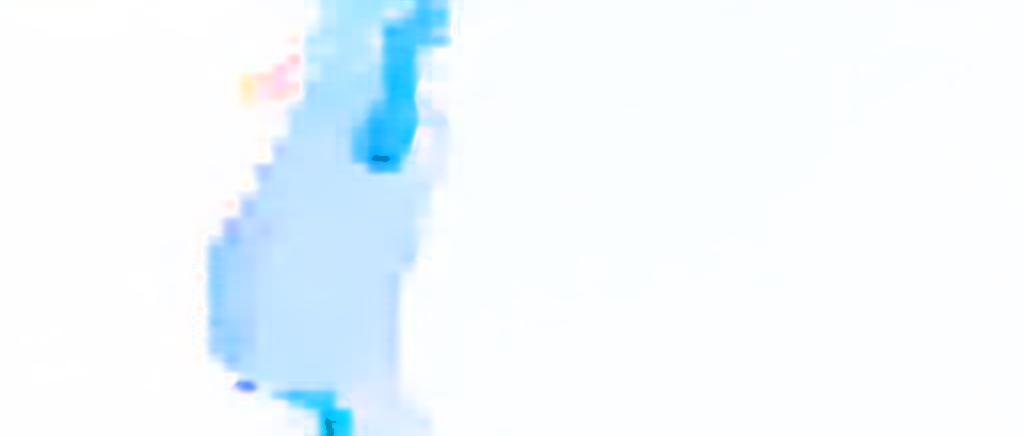}{1.31} \\
 & \includegraphics[width=\flowqualwidth]{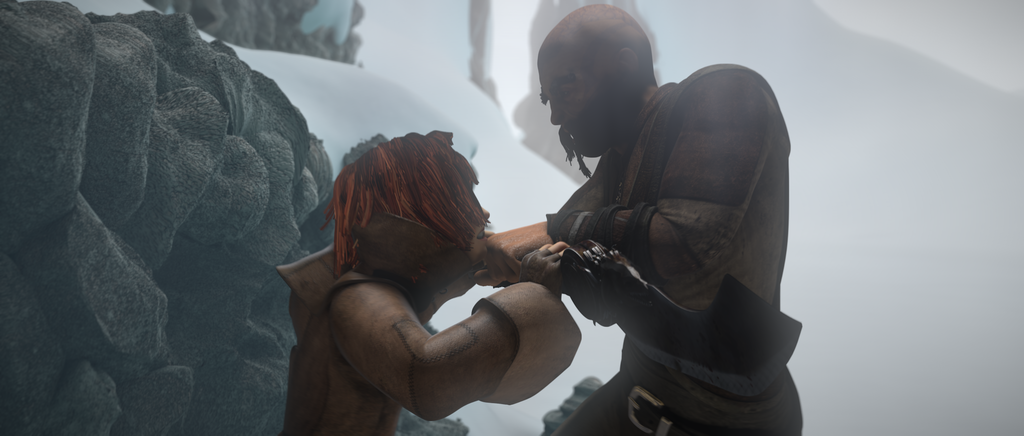} & \includegraphics[width=\flowqualwidth]{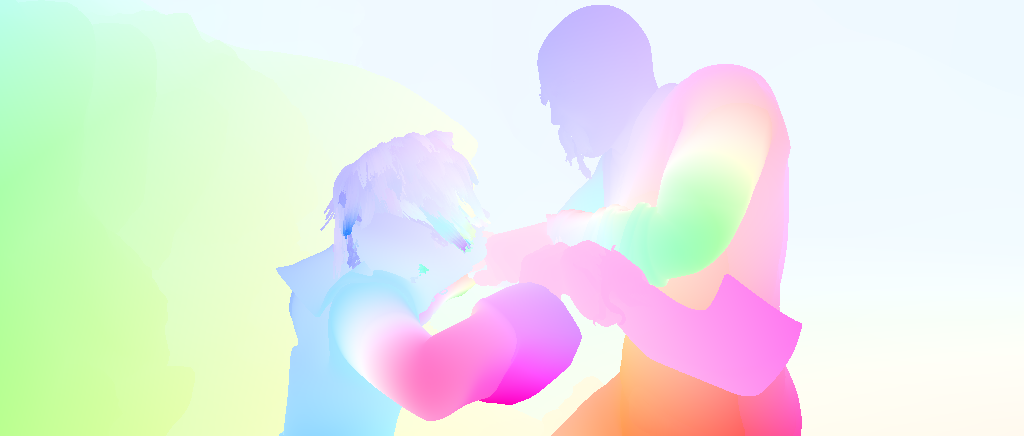} & \flowqualtile{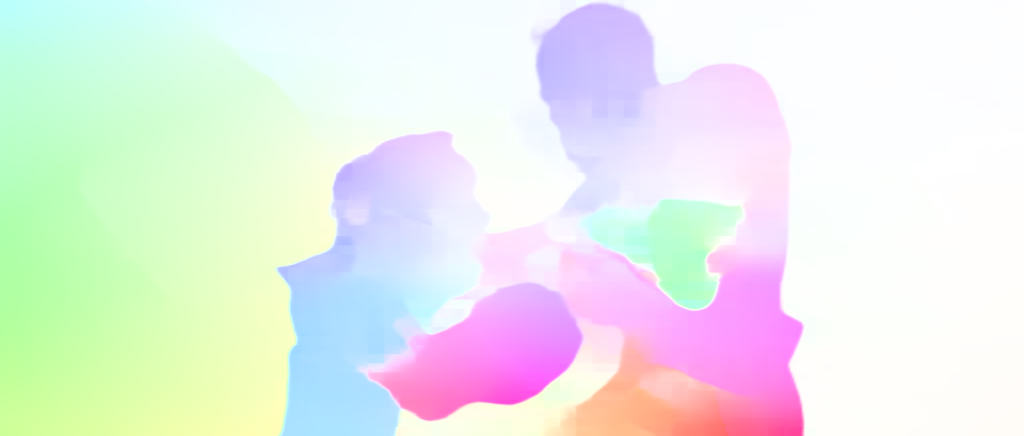}{1.19} & \flowqualtile{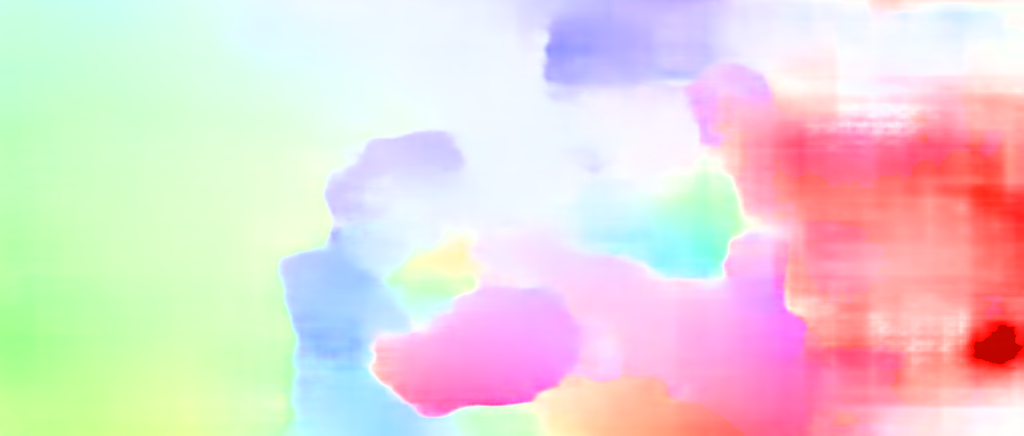}{3.39} & \flowqualtile{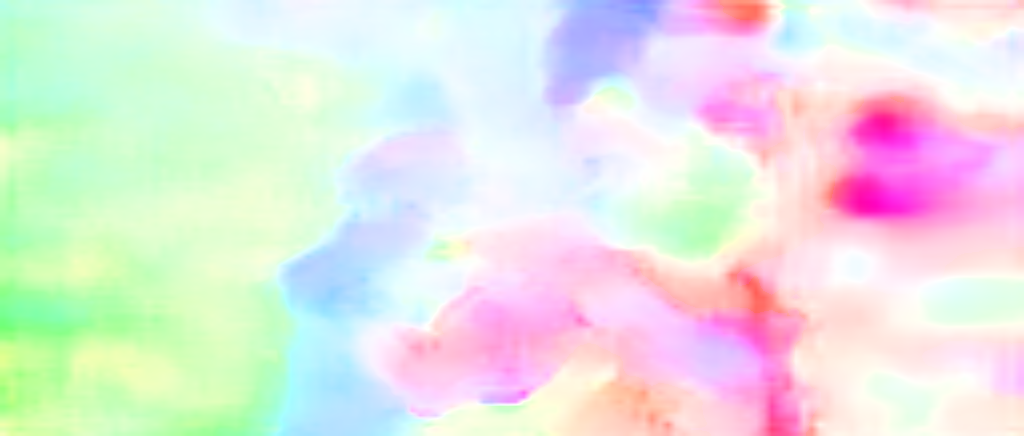}{2.86} & \flowqualtile{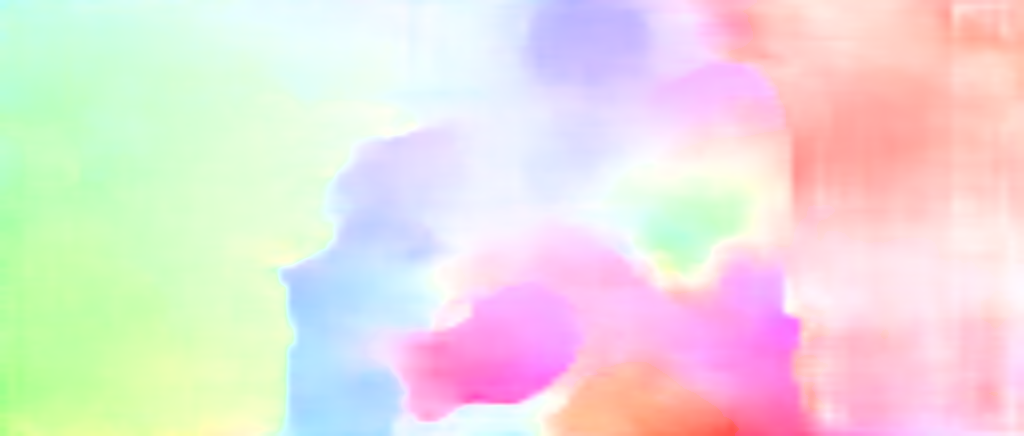}{2.51} & \flowqualtile{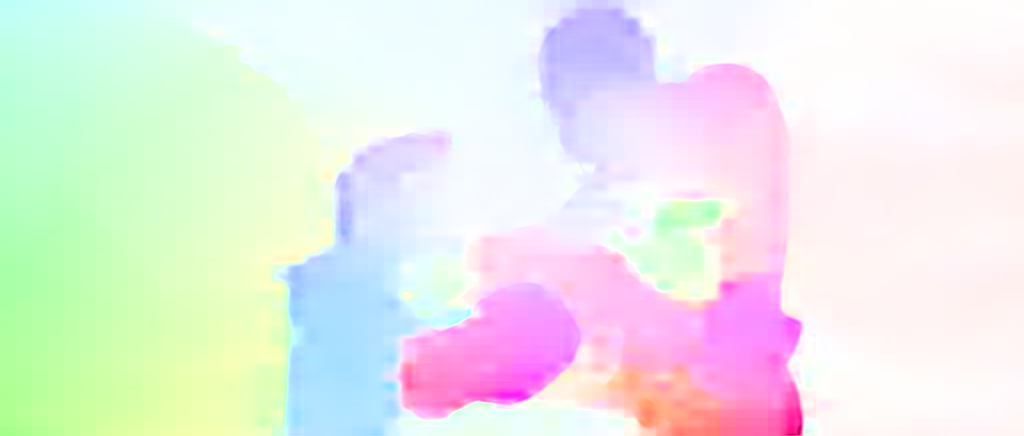}{1.52} \\
\end{tabular}
\caption{\textbf{Qualitative optical-flow comparison.} Middlebury color coding (hue: direction; brightness: magnitude). Columns show the input, ground truth, RAPIDFlow, EdgeFlowNet, NanoFlowNet, FastFlowNet, and FlowState. The number in each panel is its full-image EPE (px).}
\label{fig:qualitative}
\end{figure*}

%% file: sec/discussion_conclusion.tex
\section{Conclusion and Limitations}

We introduced FlowState, which uses the current displacement as its only evolving decoder state and uses it to guide correspondence retrieval. Our results show that learned recurrent history can often be removed without substantially affecting accuracy, provided that motion-directed matching is preserved. Combined with compact updates and structured correspondence, this principle yields a small optical-flow model and a modular recipe for reducing the size and computation of existing decoders. The resulting architecture also improves memory efficiency at high resolutions, demonstrating the potential of task-specific geometric state for frugal optical flow.

FlowState nevertheless involves trade-offs. Its structured reader approximates unrestricted correspondence, exchanging some matching accuracy for reduced memory. This advantage is resolution-dependent and can be less pronounced at lower resolutions. Furthermore, current embedded implementations remain latency-limited despite their reduced model size and memory requirements. More efficient correspondence approximations, resolution-adaptive designs and hardware-specific optimization are natural next steps toward practical real-time optical flow on edge devices.

%% file: supp/body.tex
\setcounter{section}{0}
\renewcommand{\thesection}{\Alph{section}}
\setcounter{table}{0}
\renewcommand{\thetable}{S\arabic{table}}
\setcounter{figure}{0}
\renewcommand{\thefigure}{S\arabic{figure}}
\setcounter{equation}{0}
\renewcommand{\theequation}{S\arabic{equation}}

\section{Overview}
\label{sup:overview}

This supplement provides additional experiments and implementation details for FlowState. Sections, tables, figures and equations without the prefix S refer to the main paper. Sec.~\ref{sup:state} compares displacement with learned decoder states, and Sec.~\ref{sup:address} tests motion-directed retrieval across decoders. Sec.~\ref{sup:transfer} traces how FlowState was developed from RAPIDFlow. Secs.~\ref{sup:bank} and~\ref{sup:scaling} describe the correlation bank, how often its reads are exact, and how memory, accuracy and latency change with input resolution. Sec.~\ref{sup:limitations} groups errors by motion magnitude. Secs.~\ref{sup:architecture}--\ref{sup:hardware} give architecture, training, evaluation and embedded deployment details.

FlowState is trained only on FlyingChairs, so all Sintel results are zero-shot. Unless stated otherwise, results are averaged over four training seeds, and experiments that require a single checkpoint use seed 0.

\section{Flow as State}
\label{sup:state}

Sec.~4.4 shows that most decoders can drop learned recurrent history with little change in accuracy. Here we ask whether the carried state should be the displacement itself or a learned representation of similar size. All ablations in this section use FlowState.

In the learned state/address variant, a learned state replaces the displacement. Two $1\times1$ convolutions with 32 intermediate channels and a ReLU decode this state into flow. The decoded flow sets the correspondence address and the output prediction, while the learned state itself enters the update network. With two channels, the learned state uses the same 24~KiB as the displacement at stride 8. We also vary the learned state from one to four channels and add one or two learned channels to the carried displacement. Finally, we add 64 channels of learned recurrent history to the displacement, which increases the carried state to 792~KiB. In this last variant, the displacement still sets the address and the prediction.

\begin{table*}[t]
\centering
\caption{\textbf{State and correspondence ablations.} Means over four training seeds. (a) The first row gives the absolute EPE of FlowState; the other rows give the EPE change relative to FlowState, so positive values indicate higher error. (b) Paired 95\% confidence intervals for the same changes. Rows are grouped by what each variant changes. Clean, Final: Sintel passes. Chairs: FlyingChairs validation. ch: channels. KiB: carried decoder state at stride 8 (FP32). $^\dagger$Additional controls trained with the unchanged recipe.}
\label{sup:tab:state_ci}
\small
\setlength{\tabcolsep}{6pt}
\renewcommand{\arraystretch}{1.2}
\textbf{(a) Mean differences}\par\smallskip
\begin{tabular*}{\textwidth}{@{\extracolsep{\fill}}lrrrr@{}}
\toprule
Carried state / read & KiB & Clean & Final & Chairs \\
\midrule
FlowState (absolute EPE) & 24 & 3.393 & 4.358 & 2.144 \\
\midrule
\multicolumn{5}{@{}l}{\textit{Learned state replaces displacement}} \\
Learned state/address, 1 ch$^\dagger$ & 12 & $+7.049$ & $+6.268$ & $+5.884$ \\
Learned state/address, 2 ch (equal storage) & 24 & $+0.727$ & $+0.530$ & $+0.689$ \\
Learned state/address, 3 ch$^\dagger$ & 36 & $+0.453$ & $+0.303$ & $+0.449$ \\
Learned state/address, 4 ch$^\dagger$ & 48 & $+0.394$ & $+0.273$ & $+0.368$ \\
\midrule
\multicolumn{5}{@{}l}{\textit{Learned channels added to displacement}} \\
Flow + 1 learned ch$^\dagger$ & 36 & $+0.196$ & $+0.140$ & $+0.109$ \\
Flow + 2 learned ch$^\dagger$ & 48 & $+0.071$ & $+0.033$ & $+0.012$ \\
$+$ Learned recurrent history (64 ch) & 792 & $+0.120$ & $-0.001$ & $-0.023$ \\
\midrule
\multicolumn{5}{@{}l}{\textit{Correspondence address changed, state unchanged}} \\
$-$ Motion-directed matching & 24 & $+0.830$ & $+0.663$ & $+0.415$ \\
$+$ Jittered read locations & 24 & $+1.554$ & $+1.442$ & $+0.899$ \\
\bottomrule
\end{tabular*}\par\vspace{6pt}
\textbf{(b) Paired 95\% confidence intervals}\par\smallskip
\begin{tabular*}{\textwidth}{@{\extracolsep{\fill}}lrrr@{}}
\toprule
Carried state / read & Clean & Final & Chairs \\
\midrule
\multicolumn{4}{@{}l}{\textit{Learned state replaces displacement}} \\
Learned state/address, 1 ch$^\dagger$ & $[3.899,\,11.007]$ & $[3.438,\,9.877]$ & $[5.428,\,6.354]$ \\
Learned state/address, 2 ch & $[0.367,\,1.205]$ & $[0.257,\,0.880]$ & $[0.500,\,0.895]$ \\
Learned state/address, 3 ch$^\dagger$ & $[0.251,\,0.700]$ & $[0.150,\,0.483]$ & $[0.402,\,0.502]$ \\
Learned state/address, 4 ch$^\dagger$ & $[0.212,\,0.614]$ & $[0.142,\,0.427]$ & $[0.319,\,0.426]$ \\
\midrule
\multicolumn{4}{@{}l}{\textit{Learned channels added to displacement}} \\
Flow + 1 learned ch$^\dagger$ & $[0.077,\,0.358]$ & $[0.014,\,0.324]$ & $[0.040,\,0.207]$ \\
Flow + 2 learned ch$^\dagger$ & $[-0.016,\,0.180]$ & $[-0.055,\,0.122]$ & $[-0.023,\,0.044]$ \\
$+$ Learned recurrent history (64 ch) & $[-0.002,\,0.277]$ & $[-0.160,\,0.124]$ & $[-0.061,\,0.010]$ \\
\midrule
\multicolumn{4}{@{}l}{\textit{Correspondence address changed, state unchanged}} \\
$-$ Motion-directed matching & $[0.388,\,1.355]$ & $[0.289,\,1.108]$ & $[0.353,\,0.481]$ \\
$+$ Jittered read locations & $[1.065,\,2.096]$ & $[0.968,\,1.973]$ & $[0.831,\,0.971]$ \\
\bottomrule
\end{tabular*}\par\vspace{3pt}
{\footnotesize Intervals that include zero establish neither an improvement nor equivalence.}
\end{table*}

At equal storage, the learned state raises Clean/Final EPE from 3.393/4.358 to 4.120/4.888, and the paired intervals exclude zero on all three evaluation sets (Table~\ref{sup:tab:state_ci}). A wider learned state reduces this gap but does not close it. With four channels, Clean EPE remains 0.394 pixels above FlowState, and the intervals still exclude zero. Adding one or two learned channels to the displacement does not lower the error, and adding 64 channels of learned history increases storage by $33\times$ without a consistent improvement. A small learned state therefore does not reproduce the benefit of carrying the displacement itself. Because the learned-state variant also changes the correspondence address, this comparison tests both roles of displacement together. Sec.~\ref{sup:address} isolates the address.

\section{Motion-Directed Retrieval}
\label{sup:address}

Displacement also determines where the decoder retrieves new correspondence evidence. The last two rows of Table~\ref{sup:tab:state_ci} change only this address and leave the carried state unchanged. Removing motion-directed matching, so that reads no longer follow the current flow, raises Clean EPE from 3.393 to 4.223. Adding random offsets to the read locations at every iteration, as described in Sec.~4.4, raises it to 4.947. The intervals for both changes exclude zero on all three evaluation sets.

\begin{table*}[t]
\centering
\caption{\textbf{Motion-directed matching across decoders.} Means over four training seeds. EPE change in pixels after replacing flow-guided retrieval with a fixed read, with paired 95\% confidence intervals in brackets; positive values indicate higher error. History: whether the decoder carries learned recurrent history. The FlowState row repeats the $-$ Motion-directed matching row of Table~\ref{sup:tab:state_ci}.}
\label{tab:s_factorial}
\small
\setlength{\tabcolsep}{3pt}
\begin{tabular*}{\textwidth}{@{\extracolsep{\fill}}llrr@{}}
\toprule
& & Clean & Final \\
\cmidrule(lr){3-3}\cmidrule(lr){4-4}
Decoder & History & $\Delta$ [95\% CI] & $\Delta$ [95\% CI] \\
\midrule
FlowState & No & +0.830 [0.388, 1.355] & +0.663 [0.289, 1.108] \\
RAFT-small & No & +0.706 [0.252, 1.235] & +0.716 [0.309, 1.203] \\
 & Yes & +0.913 [0.451, 1.480] & +0.935 [0.467, 1.539] \\
SEA-RAFT-S & No & +0.674 [0.324, 1.107] & +0.830 [0.336, 1.467] \\
 & Yes & +0.696 [0.343, 1.126] & +0.615 [0.269, 1.018] \\
RPKNet & No & +0.515 [0.225, 0.866] & +0.479 [0.203, 0.836] \\
 & Yes & +0.461 [0.199, 0.792] & +0.470 [0.205, 0.795] \\
\bottomrule
\end{tabular*}
\end{table*}

\paragraph{Correspondence across architectures.} We repeat this test with three existing decoders, each with and without learned history (Table~\ref{tab:s_factorial}). The motion-directed query is replaced by a fixed read: a learned $1\times1$ projection of a window centered at zero displacement. The flow input to the motion encoder is unchanged. The projection is initialized as a one-hot selection of the central window. Since it adds parameters, the error increase is not caused by a smaller model. The fixed read increases EPE on both Sintel passes for FlowState and all three decoders, with and without learned history, and all paired intervals exclude zero. On Clean, the increase with learned history does not differ significantly from the increase without it, because the intervals for their difference include zero. Motion-directed retrieval therefore helps whether or not the decoder carries learned history.

\section{Development of FlowState}
\label{sup:transfer}

The conversions in Table~4 keep the overall refinement design of each host architecture. FlowState was instead developed from RAPIDFlow by changing the encoder, update network, correspondence retrieval and upsampler together. Table~\ref{tab:s_development} lists these changes in the order they were made. All rows are trained on FlyingChairs with the recipe in Sec.~\ref{sup:training}.

\begin{table*}[t]
\centering
\caption{\textbf{Development of FlowState.} EPE in pixels; lower is better. Cumulative changes to RAPIDFlow, all trained with the same recipe; each row adds one change to the row above. Updates: total refinement iterations, run at strides 32/16/8 as 4/4/4 (12) or 4/4/6 (14). The last row reduces the correspondence query to the $5\times5$ window of Sec.~3.2. Per-call BatchNorm: a separate BatchNorm for each application of a shared block. The first row and the last three rows use four seeds; the others use two.}
\label{tab:s_development}
\small
\begin{tabular}{lrrrrrr}
\toprule
Configuration & Params (M) & GMAC & Updates & Clean $\downarrow$ & Final $\downarrow$ & Chairs $\downarrow$ \\
\midrule
RAPIDFlow (same recipe) & 1.646 & 21.847 & 12 & 4.230 & 5.085 & 2.463 \\
$+$ Structured bank and reader & 1.646 & 21.259 & 12 & 4.309 & 5.151 & 2.496 \\
$+$ Shared encoder & 1.491 & 20.531 & 12 & 4.455 & 5.235 & 2.545 \\
$+$ Compact motion encoder & 0.732 & 8.295 & 12 & 4.671 & 5.375 & 2.910 \\
$+$ Lightweight flow head & 0.594 & 6.062 & 12 & 4.733 & 5.465 & 3.144 \\
$+$ Per-call BatchNorm/ReLU, zero depthwise init. & 0.597 & 6.062 & 12 & 5.927 & 6.345 & 3.658 \\
$+$ Kaiming depthwise initialization & 0.597 & 6.062 & 12 & 3.266 & 4.183 & 1.877 \\
$+$ Learned upsampler (softmax weights) & 0.452 & 6.179 & 12 & 3.304 & 4.202 & 1.860 \\
$+$ Affine weights & 0.452 & 6.194 & 12 & 3.529 & 4.406 & 2.134 \\
$+$ 4/4/6 updates & 0.452 & 7.365 & 14 & 3.466 & 4.305 & 2.053 \\
\midrule
$-$ Learned history & 0.376 & 7.057 & 14 & 3.348 & 4.316 & 2.104 \\
FlowState ($5\times5$ query) & \textbf{0.369} & 6.815 & 14 & 3.393 & 4.358 & 2.144 \\
\bottomrule
\end{tabular}
\end{table*}

The compact motion encoder and flow head reduce the parameter count from 1.491M to 0.594M. Initialization matters in the resulting network. With zero-initialized depthwise kernels, Clean EPE is 5.927, and Kaiming initialization lowers it to 3.266 at the same parameter and GMAC counts. The learned upsampler with softmax weights reduces the parameter count to 0.452M. Affine weights (Sec.~\ref{sup:architecture}) sum to one without a spatial softmax, which simplifies the deployment graph; Clean EPE rises from 3.304 to 3.529. The 4/4/6 schedule, the removal of learned history and the $5\times5$ query of Sec.~3.2 then give FlowState. The 4/4/6 model with and without learned history forms the first block of Table~3. Compared with RAPIDFlow trained with the same recipe, FlowState has $4.5\times$ fewer parameters and lowers zero-shot Clean/Final EPE from 4.230/5.085 to 3.393/4.358. Because the changes are cumulative, each row shows the effect of one change given the earlier ones, not an independent ablation.

\section{Structured Correspondence}
\label{sup:bank}

Sec.~3.2 stores matching scores at a fixed set of displacement offsets, which we call knots, and interpolates between them. This section lists the knots, defines the interpolation, and measures how often reads fall where the interpolation is exact.

\begin{figure*}[t]
\centering
\includegraphics[width=\textwidth]{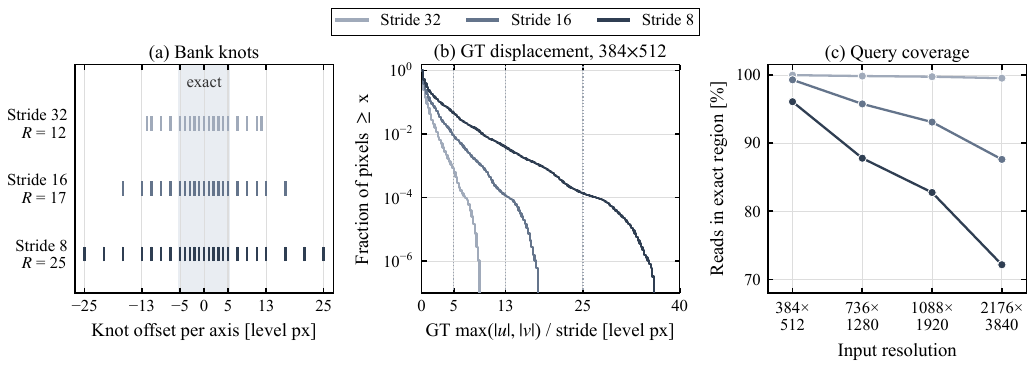}
\caption{\textbf{Bank coverage.} (a) Knots at each pyramid level; shading marks the unit-spaced region, where reads are exact. (b) Distribution of ground-truth displacement in feature pixels at $384\times512$. (c) Percentage of reads in the unit-spaced region as input resolution increases (209 Sintel pairs, seed 0).}
\label{sup:fig:coverage}
\end{figure*}

\paragraph{Knots and interpolation.} The knots per axis at strides 32, 16 and 8 (Fig.~\ref{sup:fig:coverage}a) are
\begin{align*}
\mathcal K_{32}&=\{0,\pm1,\ldots,\pm5,\pm7,\pm9,\pm11,\pm12\},\\
\mathcal K_{16}&=\{0,\pm1,\ldots,\pm5,\pm7,\pm9,\pm11,\pm13,\pm17\},\\
\mathcal K_{8}&=\{0,\pm1,\ldots,\pm5,\pm7,\pm9,\pm11,\\
&\qquad \pm13,\pm17,\pm21,\pm25\},
\end{align*}
giving $G_\ell=19$, 21 and 25 knots and outer radii $R_\ell=12$, 17 and 25 feature pixels. Up to $\pm5$, adjacent knots are one feature pixel apart; we call this the unit-spaced region. Beyond it, the spacing grows to two and then four feature pixels. For the ordered knots $\kappa_i$ of one level, the interpolation weight of knot $i$ at offset $t$ is
\begin{equation}
\phi_i(t)=\left[\min\left(\frac{t-\kappa_{i-1}}{\kappa_i-\kappa_{i-1}},\frac{\kappa_{i+1}-t}{\kappa_{i+1}-\kappa_i}\right)\right]_+,
\end{equation}
where $[z]_+=\max(0,z)$. This is linear interpolation between the two nearest knots. Virtual knots at $\pm(R_\ell+1)$ hold zero scores, so the weights fall to zero one feature pixel beyond the bank boundary. With current displacement $u=(u_h,u_v)$, the query at offset $d=(d_h,d_v)\in\{-2,\ldots,2\}^2$ reads the bank at $u+d$. The matrices in Eq.~(4) therefore have entries $(\Phi^h)_{ia}=\phi_i(u_h+a)$ and $(\Phi^v)_{ia}=\phi_i(u_v+a)$ for $a\in\{-2,\ldots,2\}$. Feature samples outside the image are set to zero.

Each score is a dot product with a feature of the second image. Interpolating between scores at integer offsets therefore gives the same result as computing the score with a bilinearly sampled feature. Reads inside the unit-spaced region are thus exact up to floating-point rounding. Outside it, interpolation between wider knots approximates the exact score.

\paragraph{Coverage.} Table~\ref{sup:tab:coverage} groups the reads at each level by their larger per-axis offset, $\max(|u_h+d_h|,|u_v+d_v|)$. At $384\times512$, more than 96\% of the reads at every level lie in the unit-spaced region, and no read exceeds the bank radius. The remaining reads have relative score errors of 0.23--0.39. Fig.~\ref{sup:fig:coverage}b shows why most reads are exact: most ground-truth motion is small in feature pixels, where the knots are dense.

The same scene motion spans more feature pixels as the input resolution grows, so fewer reads fall in the unit-spaced region (Fig.~\ref{sup:fig:coverage}c). At $2176\times3840$, 72.2\% of stride-8 reads lie in this region, and 99.7\% remain within the bank radius. The wider knots thus keep nearly all reads inside the bank without storing more scores per location, at the cost of approximate scores for reads outside the unit-spaced region.

\begin{table}[t]
\centering
\caption{\textbf{Where correspondence reads fall.} Percentage of individual score queries, over all 25 query offsets and all refinement iterations, at each stride on 209 Sintel pairs (every fifth pair, seed 0) at $384\times512$, grouped by the larger per-axis offset in feature pixels. The first column is the unit-spaced region. Parentheses give the relative score error $\sum|q-q_{\rm exact}|/\sum|q_{\rm exact}|$, where $q_{\rm exact}$ is the score computed with a bilinearly sampled feature. --: no knots in this range.}
\label{sup:tab:coverage}
\footnotesize
\setlength{\tabcolsep}{3pt}
\begin{tabular*}{\columnwidth}{@{\extracolsep{\fill}}lrrrr@{}}
\toprule
& \multicolumn{4}{c}{Larger per-axis offset (feature pixels)} \\
\cmidrule(l){2-5}
Stride & $\leq5$ & $(5,13]$ & $(13,R_\ell]$ & $>R_\ell$ \\
\midrule
32 & 99.991 & 0.009 (0.230) & -- & 0 \\
16 & 99.302 & 0.698 (0.325) & 0 & 0 \\
8 & 96.088 & 3.777 (0.240) & 0.134 (0.391) & 0 \\
\bottomrule
\end{tabular*}
\end{table}

\section{Memory and Resolution Scaling}
\label{sup:scaling}

\begin{figure*}[t]
\centering
\includegraphics[width=\textwidth]{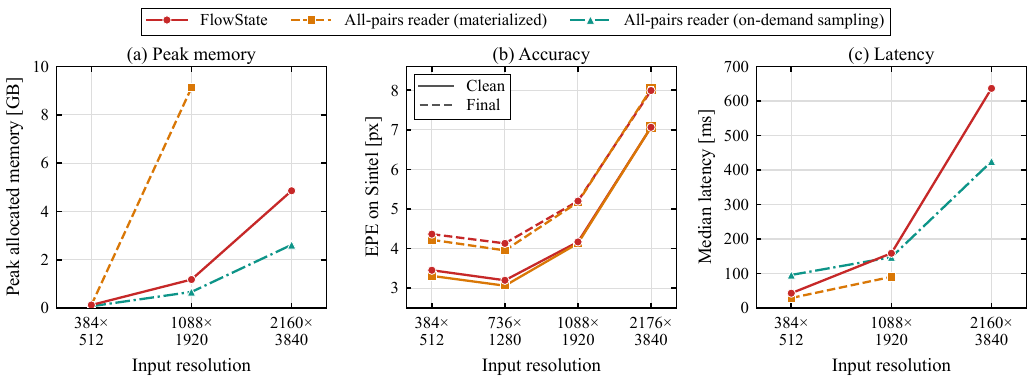}
\caption{\textbf{Correspondence retrieval at increasing input resolution.} (a) Peak GPU memory, (b) Sintel EPE and (c) median latency for FlowState and for the all-pairs reader, implemented with a materialized correlation volume or with on-demand sampling. Seed 0. Memory and latency are measured on an RTX A5000 (FP32, batch size one). The materialized volume runs out of GPU memory at $2160\times3840$.}
\label{sup:fig:scaling}
\end{figure*}

Sec.~4.3 and Fig.~3 compare the memory of FlowState with existing models. Here we separate the effect of the correspondence representation. We train a FlowState variant with an all-pairs reader, which reads the same $5\times5$ window from the exact all-pairs correlation instead of the bank and has the same number of parameters. At $384\times512$, the all-pairs reader reaches 3.334/4.239 Clean/Final EPE, compared with 3.393/4.358 for FlowState, while its correlation storage is 37.75~MB instead of 7.70~MB.

We run the all-pairs model in two ways. The materialized implementation computes and stores the full correlation volume before refinement. The on-demand implementation computes only the requested scores at each iteration by bilinearly sampling the second feature map. The two implementations use the same weights and agree within $2.54\times10^{-4}$ pixels on 50 Sintel pairs. Our on-demand implementation is plain PyTorch, not the optimized exact sampler of Briedis et al.~\cite{fs_new_briedis}.

\paragraph{Memory.} As the input grows from $384\times512$ to $1088\times1920$, peak memory increases by $76.6\times$ for the materialized volume, compared with $9.6\times$ for FlowState and $9.1\times$ for on-demand sampling (Fig.~\ref{sup:fig:scaling}a). At $1088\times1920$, on-demand sampling uses 633.9~MiB, FlowState 1123.8~MiB and the materialized volume 8698.3~MiB. On-demand sampling uses the least memory, but it relies on flow-dependent spatial sampling, which our accelerator toolchains cannot compile (Sec.~\ref{sup:hardware}). FlowState keeps memory growth close to on-demand sampling while using only fixed-shape operations.

The $6.9\times$ ratio in Sec.~4.3 compares the materialized volume with the training implementation of FlowState, which uses 1267.6~MiB at $1088\times1920$. Fig.~3 and the values above use a separate FlowState implementation (1123.8~MiB), and the $7.6\times$ ratio in Fig.~3 is relative to RAPIDFlow (8566.7~MiB). The two ratios therefore have different baselines.

\begin{figure*}[t]
\centering
\includegraphics[width=\textwidth]{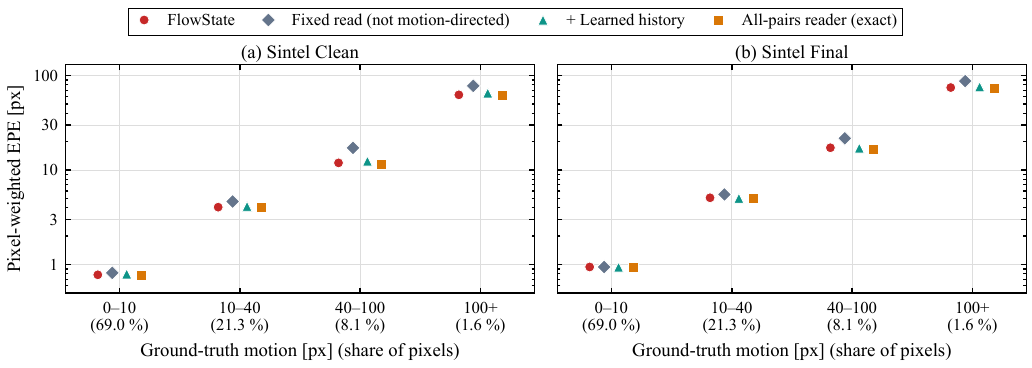}
\caption{\textbf{Accuracy across motion magnitudes.} Zero-shot Sintel (a) Clean and (b) Final EPE for pixels grouped by ground-truth motion magnitude; the share of pixels in each group is given in parentheses. EPE is averaged over all pixels in a group rather than per image. Fixed read: FlowState without motion-directed matching. $+$ Learned history: FlowState with 64 learned history channels (Table~\ref{sup:tab:state_ci}). All-pairs reader: exact correlation (Sec.~\ref{sup:scaling}).}
\label{sup:fig:strata}
\end{figure*}

\paragraph{Accuracy.} FlowState and the all-pairs reader lose accuracy at a similar rate as the resolution increases (Fig.~\ref{sup:fig:scaling}b). This comparison uses the seed-0 checkpoints of both models, trained under the same protocol. Over all 1041 Clean pairs, Clean EPE is 4.169 for FlowState and 4.133 for the all-pairs reader at $1088\times1920$, and 7.065 and 7.067 at $2176\times3840$. The bounded bank therefore does not explain the higher error at large inputs.

Sec.~4.3 reports that FlowState's Clean EPE rises from 2.740 at native Sintel resolution to 6.680 at four times the input scale. In that experiment, both sides of the native $436\times1024$ frames are scaled by 1, 2 or 4 on 209 Clean pairs, and FlowState reaches 4.357 at twice the scale. RAPIDFlow (2.243 and 2.176) and RAFT-small (1.922 and 2.059) have lower errors at the first two scales but exceed GPU memory at four times the scale.

\paragraph{Latency.} Lower memory does not give lower GPU latency where the materialized volume fits in memory (Fig.~\ref{sup:fig:scaling}c). On-demand sampling is $1.6$--$3.3\times$ slower than the materialized volume, and FlowState is slower than on-demand sampling at larger resolutions.

\paragraph{Memory allocation.} At $1088\times1920$, the carried flow occupies 0.25~MiB, compared with 7.97~MiB for 64 learned channels, while the bank tensors occupy 94.36~MiB. Peak allocation occurs while the stride-8 bank is built, so reducing the carried state alone has little effect on peak inference memory. The memory and latency sweep uses $2160\times3840$ as its largest size, padded internally to a multiple of 32; the accuracy sweep and Fig.~3 use $2176\times3840$.

\paragraph{Measurement protocol.} We use an RTX A5000 with FP32, batch size one, no gradients and TF32 matrix arithmetic disabled. Each resolution runs in a fresh process, and peak allocated memory is recorded with \texttt{torch.cuda.max\_memory\_allocated}, including weights and inputs. Latency is the median of 50 runs after 10 warm-up runs on random inputs. On-demand correlation at offset $d$ is $\langle F_1(x),\operatorname{bilinear}(F_2,x+u+d)\rangle/\sqrt{128}$, with zero padding. For the accuracy curves, both images are resized from $436\times1024$, and the predicted flow is mapped back to the ground-truth grid.

\section{Failure Analysis}
\label{sup:limitations}

To see where FlowState makes its largest errors, we group Sintel pixels by ground-truth motion magnitude (Fig.~\ref{sup:fig:strata}). Most pixels move less than 10 pixels, and only 1.6\% move more than 100 pixels. Motion-directed retrieval matters most for large motion. Without it, Clean EPE rises from 11.9 to 17.2 at 40--100 pixels and from 62.6 to 77.9 above 100 pixels. FlowState and the all-pairs reader have similar errors above 100 pixels, so the bounded bank does not account for these failures. Occluded pixels also remain difficult, with an EPE of 20.7.

\section{Architecture Details}
\label{sup:architecture}

\paragraph{Encoder.} A $7\times7$ convolution with stride 4 and padding 3 maps the input to 64 channels, followed by BatchNorm without an activation. The shared stage is then applied three times, producing features at strides 8, 16 and 32. Each application starts with its own BatchNorm, followed by the shared $2\times2$ stride-2 convolution and four 64-channel NeXt1D blocks. Each block applies a $7\times7$ depthwise convolution factorized into $1\times7$ and $7\times1$ filters, a BatchNorm that is separate for each application, a two-layer pointwise MLP with expansion factor four and ReLU, and a residual connection whose branch is scaled by a learned per-channel factor initialized to one. The depthwise filters use Kaiming uniform initialization and zero biases. A shared $1\times1$ projection maps the features at each level to 128 channels. Both images pass through the encoder together as one batch. Table~\ref{sup:tab:params} lists the parameters and GMAC of each module. The encoder has the most parameters, and the decoder accounts for the largest share of the computation.

\begin{table}[t]
\centering
\caption{\textbf{FlowState parameters and computation by module.} GMAC at $384\times512$, counted as described in this section. Decoder: update network without the motion encoder and flow head.}
\label{sup:tab:params}
\small
\begin{tabular*}{\columnwidth}{@{\extracolsep{\fill}}lrr@{}}
\toprule
Module & Params & GMAC \\
\midrule
Encoder & 172,736 & 1.588 \\
Context projection & 16,512 & 0.066 \\
Motion encoder & 74,652 & 1.644 \\
Decoder & 86,976 & 1.964 \\
Flow head & 13,826 & 0.304 \\
Learned upsampler & 3,808 & 0.585 \\
Bank construction & 0 & 0.585 \\
Bank reads & 0 & 0.079 \\
\midrule
Total & 368,510 & 6.815 \\
\bottomrule
\end{tabular*}
\end{table}

\paragraph{Motion encoder and update network.} The motion encoder maps the 25 correlation scores to 128 channels with a $1\times1$ convolution and the two flow components to 32 channels with a $7\times7$ convolution. Each branch applies a ReLU and a residual block made of a $7\times7$ depthwise convolution, ReLU, $1\times1$ convolution, residual addition and ReLU. A $1\times1$ convolution and another residual block fuse the two branches into 126 channels, and concatenating the displacement gives the 128-channel motion feature $m_k^\ell$ of Eq.~(2). This feature is concatenated with the fixed 64-channel inputs $s^\ell$ and $c^\ell$. The result passes through BatchNorm, a $1\times1$ projection to 64 channels, two NeXt1D blocks and tanh, which gives the transient feature $h_k^\ell$. The flow head applies a $7\times7$ depthwise convolution, ReLU, a $1\times1$ convolution to 128 channels, ReLU and a $3\times3$ convolution to the two-channel correction $\Delta u_k^\ell$.

Between levels, the displacement is doubled and bilinearly resized with \texttt{align\_corners=True}. During training, the learned upsampler is applied after every stride-8 iteration; at inference, it is applied only after the last one.

\paragraph{Learned upsampler.} Let $E$ denote two $3\times3$ convolutions on $I_1$ with 16 output channels each and a ReLU between them. Let $h^8$ be the transient decoder feature from the last stride-8 update, $u^8$ the displacement after that update, and $W$ a $1\times1$ projection of $h^8$ from 64 to 16 channels. For coarse cell $c$, neighbor offset $r=(r_y,r_x)\in\{-1,0,1\}^2$ and position $p=(i,j)\in\{0,\ldots,7\}^2$ inside the cell, the keys and logits are
\begin{align}
k&=\operatorname{AvgPool}_8(E(I_1))+W(h^8),\\
a_{c,p,r}&=\tfrac14\langle E(I_1)(8c+p),\,k(c+r)\rangle+\pi(p,r),
\end{align}
where $\pi(p,r)=-\lVert p-(3.5+8r_y,\,3.5+8r_x)\rVert_2^2/(2\sigma^2)$ is a fixed spatial prior with $\sigma=4$ input pixels. With $t_{c,p,r}=\tanh(a_{c,p,r})$, the weights and the upsampled flow are
\begin{align}
w_{c,p,r}&=\tfrac19+t_{c,p,r}-\tfrac19\textstyle\sum_{r'}t_{c,p,r'},\\
\hat u(8c+p)&=8\textstyle\sum_{r}w_{c,p,r}\,u^8(c+r).
\end{align}
The weights sum to one but can be negative. These affine weights replace the softmax weights of the earlier upsampler in Table~\ref{tab:s_development}. The key map and the coarse flow are replicate-padded at image boundaries.

\paragraph{Host-specific conversions.} The stages S, SLIM, CMP and SCR are defined in Sec.~3.4. Each configuration in Table~4 is trained independently and compared with the original host decoder. Table~2 reports results averaged over four seeds, whereas the architectural conversions in Table~4 use seed 0.

In S, the hidden input is reset at every update to the initial tensor computed from the context features. RAPIDFlow also drops the hidden state that it passes between pyramid levels. In SLIM, RAFT-small uses a $3\times3$ convolution and tanh on its context and motion features, SEA-RAFT-S removes the hidden input to its first ConvNeXt block, RPKNet keeps two feed-forward partial-kernel stages, and DPFlow keeps the candidate update but removes the reset and update gates.

In CMP, the motion encoder and flow head are replaced while the host output interfaces are kept. SEA-RAFT-S and DPFlow therefore still accept 324 and 81 correspondence channels, respectively, and keep six-channel flow heads.

In SCR, the bank is built from the host matching features with the FlowState radii. Where the host expects a different number of correspondence channels, a learned projection maps the 25 retrieved scores to that number. The hosts' convex upsampling, which combines neighboring coarse flows with softmax weights, is replaced with affine upsampling, and BatchNorm and ReLU are applied per call where export requires it. The RAPIDFlow SCR model keeps its unshared encoder, zero depthwise initialization and 4/4/4 updates, and projects the 25 scores to 81 channels with radii 12/17/25.

For the history-removal experiments in Table~2, RAFT-small and RPKNet use 12 updates, DPFlow uses four updates per level, and SEA-RAFT-S uses four updates with an ImageNet-initialized ResNet-18 encoder. The learning rate is $4\times10^{-4}$ for RPKNet and $2.5\times10^{-4}$ for the other hosts.

\paragraph{Operation counting.} We count convolutions, matrix products and tensor contractions, and exclude elementwise operations, normalization, interpolation, padding and the construction of interpolation weights. The PyTorch counter excludes \texttt{GridSample}; TensorFlow models are counted separately. RAFT-small uses 32 updates in Table~1 (89.15 GMAC), compared with 35.34 GMAC at 12 updates.

\section{Training and Evaluation}
\label{sup:training}

\paragraph{Training.} We train FlowState from random initialization on 22,232 FlyingChairs pairs~\cite{dosovitskiy2015flownet}, using the settings in Table~\ref{sup:tab:training}. Images are in BGR order, normalized to $[-1,1]$ and replicate-padded on both sides of each axis to a multiple of 32. The predicted flow is cropped back to the input grid. Coarse-level predictions are bilinearly upsampled for the loss, and stride-8 predictions use the learned upsampler. All 14 predictions are supervised at input resolution:
\begin{equation}
\mathcal L=\sum_{i=0}^{13}0.8^{13-i}\,\operatorname{mean}_{B,2,H,W}\left[V\,|\hat u_i-u_{\rm gt}|\right],
\end{equation}
where the mean is taken over the batch, both flow components and all pixels, and $V=\mathbf{1}[\mathrm{valid}\geq0.5]\,\mathbf{1}[\lVert u_{\rm gt}\rVert_2<400]$ masks invalid pixels and ground-truth motion of 400 pixels or more. Masked entries count as zeros in the mean.

\begin{table}[t]
\centering
\caption{\textbf{FlowState training configuration.} $U(a,b)$: uniform distribution. LR: learning rate.}
\label{sup:tab:training}
\footnotesize
\begin{tabularx}{\columnwidth}{@{}l>{\raggedright\arraybackslash}X@{}}
\toprule
Setting & Configuration \\
\midrule
Crop & $352\times480$ \\
Augmentation & Scale $2^{U(-0.1,1.0)}$, stretch $2^{U(-0.2,0.2)}$; brightness, contrast, saturation 0.4; hue $0.5/\pi$; independent color jitter with probability 0.2; Gaussian noise $\sigma\sim U(0,0.02)$; patch erasing on frame 2 with probability 0.5 (1--3 patches, 50--100 pixels, filled with mean color); horizontal/vertical flips with probabilities 0.5/0.1. \\
Optimizer & AdamW, LR $2.5\times10^{-4}$, weight decay $10^{-4}$, one-cycle linear schedule (5\% warm-up, initial/final LR $10^{-5}/10^{-9}$, no momentum cycling), gradient norm clipping 1.0. \\
Schedule & Batch size 8 (two GPUs, four each), synchronized BatchNorm, FP32, no gradient accumulation, 25 epochs (69,475 steps). \\
Checkpoint & Lowest FlyingChairs validation EPE; seeds 0--3; single-checkpoint experiments use seed 0 (epoch 24). \\
\bottomrule
\end{tabularx}
\end{table}

\paragraph{Evaluation.} Both frames are resized to $384\times512$ with bilinear interpolation, without preserving the aspect ratio. The predicted flow is resized to the ground-truth grid with \texttt{align\_corners=False}, and its components are scaled by $W_{\rm gt}/512$ and $H_{\rm gt}/384$. EPE is averaged over the valid pixels of each pair and then over pairs; the motion-grouped results in Fig.~\ref{sup:fig:strata} are averaged over pixels instead. For Sintel~\cite{butler2012sintel}, pixels with ground-truth motion of $10^4$ or more are invalid. We evaluate 1041 pairs per Sintel pass and 640 FlyingChairs validation pairs. For NanoFlowNet, we divide the raw predictions by $510/112$ to recover input-image units, following its training pipeline. The published NanoFlowNet results use a different resolution, and the training provenance of the evaluated checkpoint is unverified.

\paragraph{Statistical analysis.} Paired 95\% confidence intervals use 20,000 percentile bootstrap resamples (random seed 0), resampling training seeds together with Sintel scenes, or with individual pairs for Chairs. Across FlowState training seeds, the standard deviation of EPE is 0.044 on Clean, 0.027 on Final and 0.010 on Chairs.

\section{Embedded Implementation}
\label{sup:hardware}

\paragraph{Module partitioning.} For accelerator deployment, FlowState is partitioned into eight modules: the shared encoder, three bank construction modules, three refinement modules and the learned upsampler. The two coarse refinement modules perform four updates each, while the finest-level module is executed six times.

\paragraph{Quantization.} We calibrate the INT8 graphs with the FP32 model on FlyingChairs training pairs 0--63. Calibration includes every refinement iteration (384 samples at the finest level). Table~\ref{sup:tab:toolchains} lists the toolchains.

\begin{table}[t]
\centering
\caption{\textbf{Embedded and mobile toolchains.} The four embedded platforms use INT8. QDQ: quantize/dequantize nodes.}
\label{sup:tab:toolchains}
\footnotesize
\begin{tabularx}{\columnwidth}{@{}l>{\raggedright\arraybackslash}X@{}}
\toprule
Platform & Export and runtime \\
\midrule
Pi 5, Orin NX & ONNX with QDQ, min--max calibration, per-channel symmetric weights and symmetric activations; ONNX Runtime and TensorRT 10.3. \\
Coral & Full-integer TFLite; Edge TPU compiler 15.0. \\
Hailo-8 & Dataflow Compiler 3.34.0, default optimization, maximum utilization 0.5, automatic external DDR allocation; HailoRT 4.23. \\
iPhone 16 & Core ML conversion and on-device inference. \\
\bottomrule
\end{tabularx}
\end{table}

\paragraph{Operator compatibility.} RAPIDFlow, FastFlowNet and NeuFlow-V2 use flow-dependent sampling, which our Coral and Hailo toolchains cannot compile. FlowState avoids such operations through fixed-shape retrieval. The SCR conversions of the five host architectures also avoid flow-dependent sampling, but other operator and quantization constraints remain, and none of their complete graphs compiles on these two accelerators. For RAFT-small, only parts compile: its encoder on Hailo and its upsampler on Coral.

\paragraph{Device execution.} The accelerator share reported in Sec.~4.6 is the fraction of frame time spent on the accelerator, not the fraction of arithmetic operations. On Hailo, refinement and upsampling take more than two thirds of the mean frame time of 425.68~ms, followed by bank construction. Device timers include host--device transfers, so these times show which stages to optimize but do not separate computation from communication.

We also compiled FlowNetS~\cite{dosovitskiy2015flownet} for Hailo. On FlyingChairs validation, FlowState reaches 3.421 EPE on Hailo, compared with 4.967 for EdgeFlowNet, 3.771 for FlowNetS and 7.333 for NanoFlowNet.

To check numerical agreement, we compare each device output with off-device reference execution. FlowState on Hailo agrees within 0.04 pixels, whereas FlowState on Coral differs by about 1.2 pixels, and EdgeFlowNet on Hailo also exceeds our 0.25-pixel tolerance. For RAPIDFlow on Jetson Orin NX, Table~5 reports TensorRT EPE of 4.42/5.43; its latency is unavailable.

\paragraph{Mobile deployment.} We convert the models to Core ML and run them on an iPhone 16, using the same input resolution and Sintel evaluation protocol as the embedded boards.

\paragraph{Timing.} All device results use the seed-0 checkpoint. We use the evaluation protocol of Sec.~4.1 on every fifth Sintel pair (209 per pass) on all five devices. For the four embedded boards, latency is the median over 500 frames after 100 warm-up frames, measured from the input tensor to flow at ground-truth resolution. The two iPhone latencies in Table~5 are the medians on Clean and Final.